\documentclass{article}
\usepackage{iclr2027_conference,times}
\usepackage[T1]{fontenc}

\usepackage{amsmath,amsfonts,bm}

\def\eqref#1{equation~\ref{#1}}

\def\1{\bm{1}}

\DeclareMathAlphabet{\mathsfit}{\encodingdefault}{\sfdefault}{m}{sl}
\SetMathAlphabet{\mathsfit}{bold}{\encodingdefault}{\sfdefault}{bx}{n}

\usepackage{amsmath}
\usepackage{booktabs}
\usepackage{longtable}
\usepackage{array}
\usepackage{pifont}
\usepackage{graphicx}
\usepackage{placeins}
\usepackage{xcolor}
\usepackage{colortbl}
\usepackage{tikz}
\usepackage[breakable]{tcolorbox}
\usepackage{hyperref}
\usepackage{url}

\definecolor{memoryIdentity}{HTML}{176B96}
\definecolor{memoryWorkspace}{HTML}{78519A}
\definecolor{memoryGrasp}{HTML}{9A5C12}
\definecolor{memoryRecovery}{HTML}{127265}
\definecolor{memoryInk}{HTML}{253746}
\definecolor{memoryBorder}{HTML}{C8D2DA}
\definecolor{memoryBackground}{HTML}{F7F9FB}
\definecolor{memoryHeader}{HTML}{EAF0F4}
\newtcolorbox{memoryprompt}[1]{
  breakable, title={#1}, title after break={#1 (continued)},
  colback=memoryBackground, colframe=memoryBorder,
  colbacktitle=memoryHeader, coltitle=memoryInk, coltext=memoryInk,
  fonttitle=\sffamily\bfseries\small,
  fontupper=\footnotesize\ttfamily\raggedright,
  boxrule=0.5pt, arc=1mm, left=7pt, right=7pt, top=5pt, bottom=5pt,
  before skip=8pt, after skip=8pt
}

\title{Genie Master-Harness: \\
An Embodied Continual Harness \\ for Persistent Multi-Robot Work}

\author{%
  \parbox[t]{\dimexpr\textwidth-2\tabcolsep\relax}{%
    \raggedright
    \textbf{JianHeng~Song}\textsuperscript{1,*}, \textbf{Mingjie~Pan}\textsuperscript{2,*},
    \textbf{Yue~Zhou}\textsuperscript{1,*}, \textbf{Sukai~Wang}\textsuperscript{1,*,\textdagger},
    \textbf{Runkun~Ju}\textsuperscript{1}, \textbf{Xiaowei~Cai}\textsuperscript{1}, \textbf{Shijie~Wu}\textsuperscript{1},
    \textbf{Shaowei~Li}\textsuperscript{1}, \textbf{Long~Zhang}\textsuperscript{1},
    \textbf{Youlun~Peng}\textsuperscript{1}, \textbf{Wangzheng~Wang}\textsuperscript{1},
    \textbf{JiangHan}\textsuperscript{1}, \textbf{Yifei~Wei}\textsuperscript{3},
    \textbf{Xiaoya~Lu}\textsuperscript{4}, \textbf{Sen~Chen}\textsuperscript{5},
    \textbf{Zonghua~Chen}\textsuperscript{4}, \textbf{Xindong~He}\textsuperscript{1},
    \textbf{Maoqing~Yao}\textsuperscript{1}, \textbf{Guanghui~Ren}\textsuperscript{1}\\[0.4em]
    \normalfont\small
    \textsuperscript{1}AGIBOT Innovation (Shanghai) Technology Co., Ltd.\quad
    \textsuperscript{2}Peking University\\
    \textsuperscript{3}Beihang University\quad
    \textsuperscript{4}Shanghai Jiao Tong University\quad
    \textsuperscript{5}Tongji University%
  }%
}

\iclrfinalcopy
\begin{document}

\maketitle
\begingroup
  \renewcommand{\thefootnote}{\fnsymbol{footnote}}
  \footnotetext[1]{Equal contribution.}
  \footnotetext[2]{Project lead.}
\endgroup
\lhead{\small\itshape Preprint}
\suppressfloats[t] 

\begin{abstract}
Persistent robot work requires general reasoning, responsive manipulation, and reliable recovery as tasks and environments change. We present \textsc{Genie Master-Harness}, an embodied continual harness for persistent multi-robot work. Its Embodied Execution Protocol (EEP) provides an extensible, bidirectional interface for capability invocation, policy guidance, physical feedback, and task continuity. We co-design the guidance interface, demonstration annotations, and policy training inputs so that policies can use agent-provided spatial cues, object references, and detailed language alongside current observations. Retained task state supports coordination and resumption, while asynchronous reflection and memory consolidate execution experience for later guidance, assessment, and recovery. In RoboDojo, the agent further uses execution evidence to revise task solutions, validate candidates through re-execution, and retain supported improvements. Across six real-world tasks, \textsc{Genie Master-Harness} achieves 78.67\% macro-averaged success versus 38.83\% for a VLM-based Dual-system baseline. Object-reference conditioning raises unseen-product retrieval success from 20\% to 92\% after fine-tuning on 1,000 SKUs, and the EEP-based workflow reaches 60.38\% success on LIBERO-Pro. On RoboDojo, the complete \textsc{Genie Master-Harness} execution configuration achieves 56.42\% mean success across five dimensions and an overall score of 61.90. These evaluations examine the complete execution framework, its guidance mechanisms, and its application across physical and simulated task domains.
\end{abstract}

\section{Introduction}

Frontier agents use external tools to translate reasoning into action across domains. The Model Context Protocol (MCP) standardizes access to these tools, but robot execution requires more than a callable interface. Actions unfold in a changing environment, and a completed tool call does not establish that the physical goal has been achieved. The agent must therefore guide ongoing control and assess progress from physical observations.
How can the generalization of frontier agents translate into dexterous, responsive robot behavior?

We present \textsc{Genie Master-Harness}, an \textbf{embodied continual harness} for persistent multi-robot work. At its core is the \textbf{Embodied Execution Protocol (EEP)}, an extensible, bidirectional interface through which a coding agent invokes robot capabilities, supplies execution guidance, and receives physical feedback. Building on hierarchical execution~\citep{liang2022codeaspolicies,shi2025hirobot}, the agent organizes task steps, invokes action policies, and uses feedback to manage progression and recovery. The harness retains assignments, confirmed progress, and dependencies to support multi-robot coordination and resumption after interruptions. 

\begin{figure}[t]
    \centering
    \includegraphics[width=\linewidth]{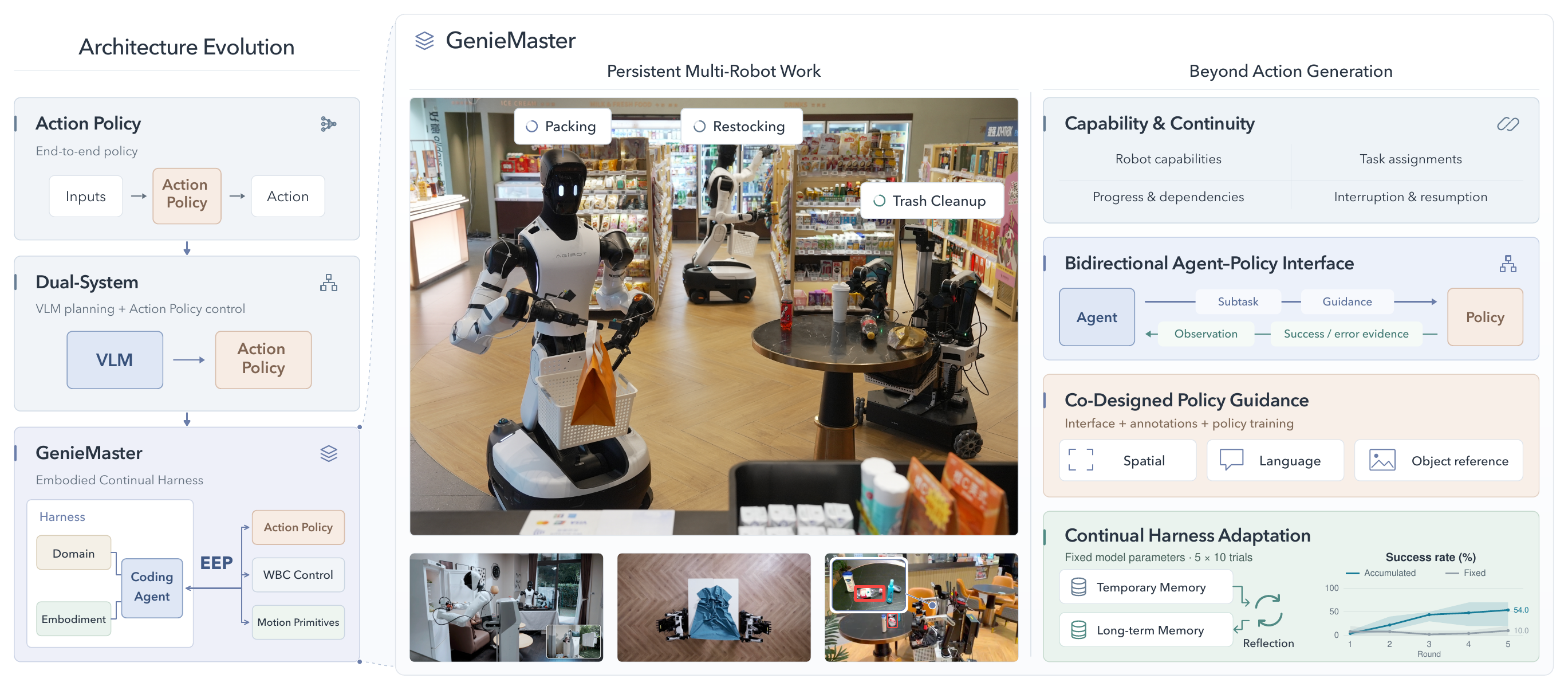}
    \caption{\textbf{Genie Master-Harness overview.} \textbf{Left:} From action policies and dual-system control to an embodied continual harness, with EEP connecting the agent to robot capabilities. \textbf{Center:} Applications of persistent multi-robot work. \textbf{Right:} Capability invocation and task continuity, the bidirectional agent--policy interface, guidance co-design, and continual improvement through reflection and memory. The curve reports office-supply search success over five rounds.}
    \label{fig:geniemaster_teaser}
\end{figure}

To translate agent-provided context into robot actions, we co-design the guidance interface, demonstration annotations, and policy training inputs. Demonstrations pair spatial cues, object references, and detailed instructions with the corresponding actions, teaching policies to use these conditions alongside current observations. Building on language- and spatially conditioned control~\citep{belkhale2024rth,dai2024racer,li2025hamster}, this design allows the agent to use EEP to guide policies with task knowledge obtained from observations, local assets, or online information. Between agent guidance updates, the policy continues to generate actions from new observations; success/error detection returns evidence of physical outcomes for guidance revision and recovery.

Physical feedback returned through EEP supports guidance revision and failure recovery during the current task and provides evidence for improving subsequent execution. Through asynchronous reflection, \textsc{Genie Master-Harness} reviews the supplied guidance, capability invocations, and their outcomes in relation to task goals, distilling reusable guidance, completion criteria, recovery procedures, and coordination strategies into long-term memory~\citep{zhang2026harnessvla,karten2026continualharness,ding2026zetta}. The agent combines these lessons with current observations to inform subsequent execution decisions. 

Across six real-world tasks, \textsc{Genie Master-Harness} achieves 78.67\% macro-averaged success, compared with 38.83\% for the vision--language model (VLM)-based Dual-system baseline. Product retrieval further evaluates the policy's ability to use agent guidance: after policy fine-tuning on 1,000 stock-keeping units (SKUs), object-reference conditioning achieves 92\% zero-shot retrieval success on unseen products, compared with 20\% for the text-only baseline. This result shows that the policy can use agent-provided object information at execution time to handle products absent from fine-tuning. On LIBERO-Pro, the EEP-based \textsc{Genie Master-Harness} workflow raises success from 10.75\% for the base policy to 60.38\%. We further evaluate \textsc{Genie Master-Harness} on RoboDojo, a simulation benchmark that assesses generalization, memory, fine manipulation, long-horizon execution, and open semantics. The complete system achieves 56.42\% mean success across five dimensions and an overall score of 61.90, compared with 50.35\% and 55.26 for PyRUA-Lean~\citep{si2026fewer}. 

In summary, our main contributions are as follows:
\begin{itemize}
    \item \textbf{An embodied execution harness for persistent multi-robot work.} We introduce \textsc{Genie Master-Harness}, centered on EEP, an extensible, bidirectional interface connecting the agent to robot capabilities. Domain organizes task workflows, while Embodiment binds capabilities to robot-specific policies and controllers. Physical feedback supports progression and recovery; retained task state enables multi-robot coordination and resumption after interruptions.
    \item \textbf{Agent--policy co-design for actionable multimodal guidance.} We co-design the guidance interface, demonstration annotations, and policy training inputs to make agent-acquired context usable during robot execution. Demonstrations pair spatial cues, object references, and detailed instructions with corresponding actions, enabling learned policies to combine agent guidance with current observations.
    \item \textbf{Validation across real-world deployment and simulation.} We evaluate the EEP-based harness in real-world multi-robot deployments and simulation benchmarks, demonstrating its effectiveness in policy-guided manipulation and persistent task execution. The complete system achieves state-of-the-art overall performance on the simulation.
\end{itemize}

\section{Related Work}

\paragraph{Interfaces between reasoning and robot control.}
Connecting high-level reasoning to robot control requires interfaces that translate task intent into executable actions. Code as Policies~\citep{liang2022codeaspolicies} and PyRUA-Lean~\citep{si2026fewer} compose robot capabilities through executable programs. ReKep~\citep{huang2024rekep} and OmniManip~\citep{pan2025omnimanip} use keypoint-based and object-centric spatial constraints, respectively. RoboNeuron~\citep{guan2025roboneuron} derives agent-callable MCP tools from ROS schemas. For learned policies, prior work explores hierarchical instruction following~\citep{shi2025hirobot}, language-guided recovery~\citep{dai2024racer}, and fine-grained language supervision~\citep{hu2026finevla}. Visual guidance includes 2D end-effector paths~\citep{li2025hamster}, point and box prompts~\citep{wang2026vpvla}, object images~\citep{zhao2025unveiling}, and subgoal images~\citep{pi2026pi07}. \textsc{Genie Master-Harness} aligns the EEP guidance interface with demonstration annotations and policy training, integrating guided execution with physical feedback and task continuity.

\paragraph{Embodied-agent harnesses and experience-driven improvement.}
Embodied-agent harnesses organize the interaction between reasoning, robot capabilities, and execution feedback over time. Feedback-based planning and skill-handoff methods use execution outcomes to guide task progression and failure recovery~\citep{huang2022inner,hu2026whatmatters,lei2026sparkvla,rui2026handoff}. Recent harnesses address monitoring, recovery, and memory of capability limitations~\citep{wang2026thea,yoon2026robobridge,zhang2026harnessvla,huang2026roboharness}. Experience-driven approaches further adapt skills, execution configurations, or runtime critics~\citep{wang2023voyager,karten2026continualharness,ding2026zetta}, with recent work studying retention-aware and evidence-gated updates~\citep{kang2026hcl,wang2026regenharness}. \textsc{Genie Master-Harness} couples policy guidance with physical feedback through EEP. Feedback supports immediate guidance revision and recovery, while asynchronous reflection and memory support agent-driven revision of execution strategies. Re-execution tests these revisions, and retained strategies and experience inform subsequent iterations.

\paragraph{Multi-robot coordination and persistent operation.}
Persistent multi-robot operation requires task allocation, coordination of dependencies, and continuity across interruptions. Related work explores language-model-based task allocation~\citep{kannan2023smartllm}, shared spatial knowledge~\citep{james2026anygoal}, memory-supported assistance~\citep{jin2026philia}, and long-term service autonomy~\citep{hawes2016strands}. \textsc{Genie Master-Harness} links task-level coordination to learned manipulation through EEP: the agent uses physical feedback to update progress and coordinate dependent tasks, while retained task state supports the resumption of unfinished work across capability invocations and robots. Experience memory informs guidance and recovery in subsequent tasks.

\section{Genie Master-Harness}

\begin{figure}[!t]
    \centering
    \includegraphics[width=\linewidth]{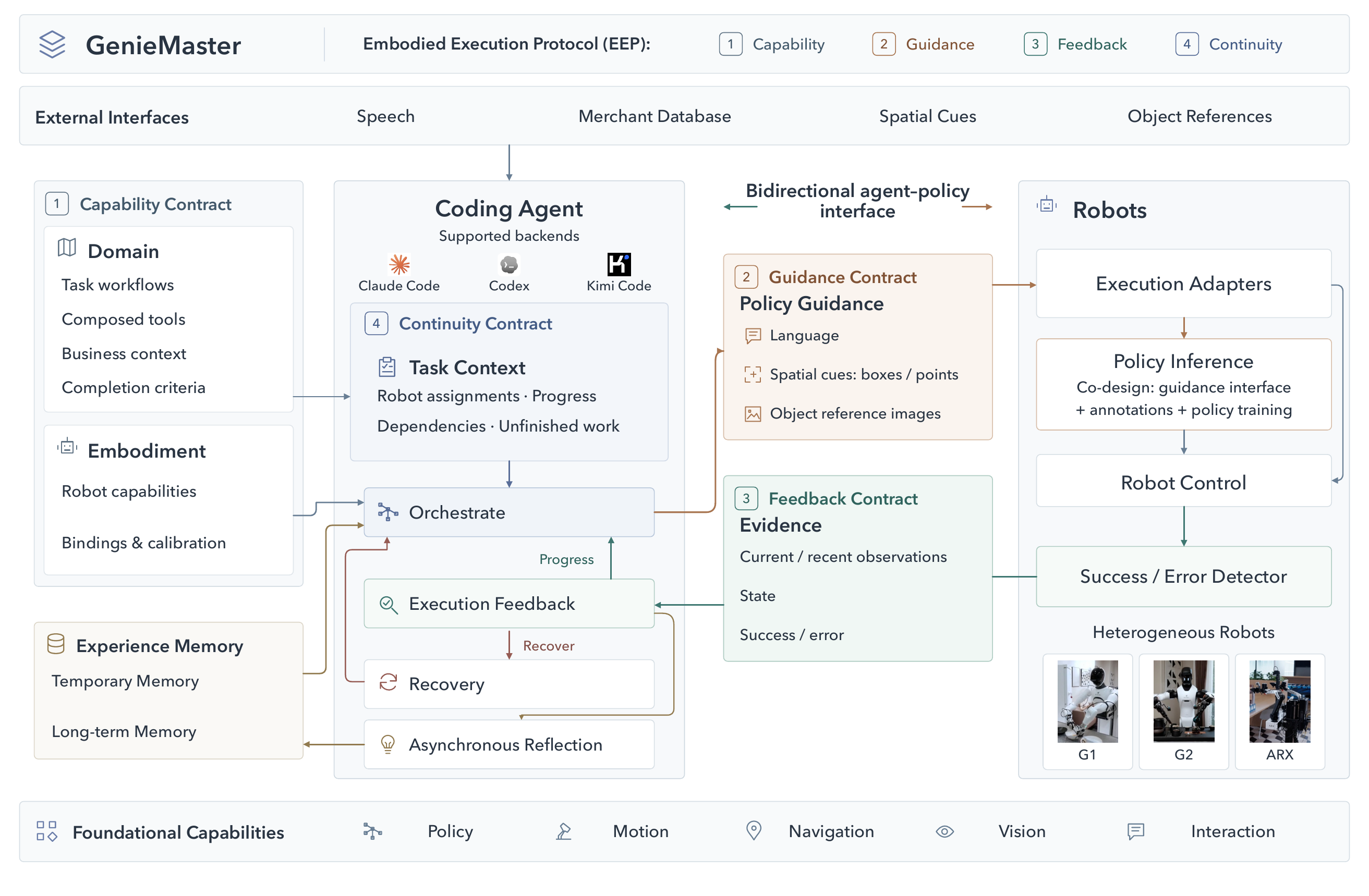}
    \caption{\textbf{Genie Master-Harness architecture.} EEP comprises four contracts: Capability (1), Guidance (2), Feedback (3), and Continuity (4). Guidance and Feedback specify bidirectional interaction between the agent and the policy. Co-design of the guidance interface, demonstration annotations, and policy training makes agent-provided guidance usable by policies. Task context retains the state of ongoing work; reflection and experience memory inform subsequent decisions.}
    \label{fig:geniemaster_architecture}
\end{figure}

\textsc{Genie Master-Harness} connects task-level reasoning with robot execution through EEP (Figure~\ref{fig:geniemaster_architecture}). The protocol defines how the agent invokes capabilities, supplies guidance, receives physical feedback, and retains task state. Action policies are trained to use this guidance, while the harness manages task progression, recovery, and multi-robot coordination. We begin with the protocol, then describe policy conditioning, online execution, and experience-driven adaptation.

\subsection{EEP: Connecting the Agent to Physical Execution}
\label{sec:embodied_architecture}

EEP defines how the agent interacts with the physical world through robot capabilities. It comprises four contracts: Capability describes callable operations and their inputs and outputs; Guidance specifies policy instructions and execution conditions; Feedback returns evidence of physical outcomes; and Continuity specifies task state retained across invocations. The agent uses these interfaces to select capabilities, convey task guidance, and receive execution feedback, while the harness manages individual invocations and ongoing work.

\paragraph{Capability invocation and robot adaptation.}
Following the MCP, the Capability contract exposes tool descriptions, input parameters, and results, allowing the agent to select capabilities in the task context. Domain and Embodiment organize task logic and robot-specific execution, respectively: Domain tools compose capabilities for perception, movement, and manipulation into workflows, while Embodiment implementations bind these capabilities to a robot's policies, controllers, and observation interfaces. For example, an item-retrieval workflow can compose \texttt{navigation}, \texttt{pick}, and \texttt{place}; each capability can also be invoked separately for observation, manipulation, or recovery. The same robot can participate in workflows from different domains, and a new robot platform can join by implementing the corresponding interfaces. Applicability remains bounded by the robot's capabilities and operating conditions.

\subsection{Agent--Policy Co-Design for Actionable Task Guidance}
\label{sec:in_context_guidance}

To make guidance supplied through EEP usable by action policies, we co-design the guidance interface, demonstration annotations, and policy training inputs. Training pairs subtask instructions, spatial cues, object references, or fine-grained language with corresponding actions, matching the representation and delivery of guidance between training and deployment. This co-design concerns the interface, annotations, and policy inputs; the coding agent and action policy are not jointly trained.

The policy receives current observations $o_t$, robot state $s_t$, a subtask instruction $\ell$, and the latest available guidance $g_t$, and predicts an action or action chunk $\hat a_t$:
\begin{equation}
    \hat a_t\sim\pi_\theta\!\left(\,\cdot\mid o_t,s_t,\ell,g_t\right).
    \label{eq:guidance_conditioned_execution}
\end{equation}
The policy continuously receives new observations and uses the most recent guidance between agent updates. Training pairs these inputs with demonstrated actions $a_t$. Visual guidance is supplied as an additional image input alongside the usual camera views.

The subtask instruction $\ell$ specifies the operation to complete, while $g_t$ provides execution conditions: spatial cues indicate where to act, object references specify target appearance, and fine-grained language supplies execution requirements. The agent selects the appropriate guidance forms for the task.

\paragraph{Spatial cues: specifying where to act.}
Bounding boxes identify target regions, and points specify grasp, contact, or placement locations. This training configuration uses boxes and points for spatial guidance; we exclude trajectories because agent-generated trajectories were insufficiently accurate in our tests. At deployment, the agent annotates an already captured head-camera image, and the policy generates actions using this guidance image alongside the latest observations.

To account for the time difference between the guidance image and the current observation, we apply temporal-offset augmentation during training. Tracking models, including SAM~3~\citep{carion2025sam3}, first extend box and point annotations on keyframes into per-frame labels. We then sample a guidance frame from the sequence between the start of the current subtask and the current observation, pairing the spatially annotated guidance frame with the current observation and target action for training (Appendix~\ref{app:guidance_training}).

\paragraph{Object references: specifying what to manipulate.}
A reference image provides the target's appearance, for example, ``Pick the item shown in \texttt{<image>}.'' The agent can retrieve references from local assets or obtain them through web search or image generation. Training pairs reference images with observations and actions for the corresponding targets: the reference identifies the object to manipulate, while current observations provide its location and state. The agent prioritizes a suitable object reference and generates spatial cues when no suitable reference is available. The two visual conditions need not be used together (Figure~\ref{fig:guidance_modalities}).

\paragraph{DensePrompt: specifying execution requirements.}
Optional DensePrompt guidance uses detailed language to specify approach direction, grasping method, or operation order, for example, ``Approach and grasp the object from the right at roughly $45^\circ$.'' Demonstrations pair these requirements with corresponding actions so that the policy can adapt its actions to the specified execution details.

\subsection{Orchestration, Feedback, and Experience Reuse}
\label{sec:online_execution}
\label{sec:harness_adaptation}

As shown in Figure~\ref{fig:geniemaster_architecture}, the agent uses robot assignments, confirmed progress, and dependencies retained in Task Context to invoke capabilities and provide guidance through EEP. The success/error detector assesses physical observations against completion criteria, providing evidence for task progression and recovery. Recoverable local errors prompt guidance revision and retries, while invalidated prerequisites prompt changes to the remaining steps. Retained task state supports multi-robot coordination and resumption after interruptions.

Temporary memory stores execution records. Asynchronous reflection examines task goals, the guidance actually supplied, and physical outcomes, consolidating reusable guidance, completion criteria, and recovery procedures into long-term memory. The agent combines these lessons with current observations to adapt subsequent task orchestration. For repeatable tasks, the agent autonomously proposes revisions, evaluates them through re-execution, and retains improvements supported by execution evidence.

\section{Experiments}
\label{sec:experiments}

We evaluate three questions: (1) Can \textsc{Genie Master-Harness} complete complex tasks and coordinate multiple robots as new work arrives? (2) How do capability composition, policy guidance, and the use of experience through EEP affect execution? (3) How does the same framework apply across task domains? We first report results on six real-world tasks and a persistent convenience-store deployment. We then examine capability and control allocation, multimodal guidance, and the use of experience, before presenting results on the standardized LIBERO-Pro and RoboDojo benchmarks.

\subsection{Experimental Setup}

The real-world evaluation covers three robot platforms---AGIBOT G1, AGIBOT G2, and ARX AC ONE---and six tasks: hosting guests, tablecloth spreading, office-supply search, item retrieval, restocking, and cleaning. The last three take place in a convenience store containing more than 1,000 products. Appendix~\ref{app:detailed_exp_setup} describes the task configurations, manipulation requirements, and evaluation procedures.

Unless otherwise stated, \textsc{Genie Master-Harness} uses Codex running GPT-5.6 Sol for task orchestration, action policies fine-tuned from $\pi_{0.5}$, and Qwen3.8-VL-27B for success and error detection. The policies trained in this study use demonstration datasets of equal total duration; annotations and training settings are detailed in Appendix~\ref{app:guidance_training}. Outside the experience studies, trials start from the same initial memory. Task state and temporary experience are retained within each trial.

The overall convenience-store comparison includes both navigation and manipulation, with policies executing both behaviors for all four methods. Although the harness supports a SLAM navigation interface, that interface is not used in this comparison. The capability-composition and product-generalization experiments are conducted at fixed locations without navigation, defining a separate comparison scope.

\subsection{End-to-End Task Execution and Persistent Work}
\label{sec:overall_performance}

\paragraph{Comparison of complete workflows.}
We compare four execution workflows on the six real-world tasks to evaluate end-to-end performance arising from task orchestration, policy guidance, and physical feedback:
\begin{itemize}
  \item Vanilla VLA: Executes one whole-task instruction, without task decomposition, instruction switching, or auxiliary guidance.
  \item Dual-system: A fine-tuned Qwen3.8-VL-27B generates and updates subtask instructions from observations during execution. The action policy follows those instructions without auxiliary guidance.
  \item \textsc{Genie Master-Harness}: A coding agent organizes tasks and guides policy execution. Success and error detection returns physical outcomes, which the agent combines with retained task state to advance steps, recover execution, or revise the plan.
  \item Human Orchestration: Humans decompose tasks, assess completion, and switch instructions, using the same policies, guidance modalities, and tools as \textsc{Genie Master-Harness}.
\end{itemize}

All policies in this comparison are fine-tuned from the same base model on the same demonstration data, with matched training steps, learning rates, and other training settings. Each is trained separately for its input and execution configuration. Qwen3.8-VL-27B generates subtasks in Dual-system and performs success and error detection in \textsc{Genie Master-Harness}. Across all tasks, \textsc{Genie Master-Harness} provides subtask instructions and selects additional guidance for each capability invocation from the modalities supported by that task (Appendix~\ref{app:detailed_exp_setup}).

\paragraph{Evaluation metrics.}
End-to-end success rate (SR) is the proportion of trials that achieve the complete task goal. Task completion (TC) averages process scores over predefined, equally weighted subgoals within each trial. Completion with a clear collision or repeated attempts receives a score of 0.5; later state changes do not reduce previously earned process scores. Human evaluators assess SR and TC separately from observed physical outcomes. Both metrics are computed over all trials in each group, including failures. Table~\ref{tab:gm_overall} reports averages across groups of trials; Overall is the unweighted mean across the six tasks.

Retries and recovery are permitted for recoverable execution errors. A trial is terminated and counted as unsuccessful for SR if the robot enters an unrecoverable state, selects the wrong object, places an object at an incorrect destination, or requires human physical assistance. SR therefore measures whether the complete goal is achieved, while TC retains credit for steps completed during execution.

\begin{table}[t]
  \centering
  \caption{Overall performance on six real-world tasks. SR and TC are assessed independently and reported as percentages. Tasks use randomized layouts, and each result is averaged across groups of trials. Overall is the unweighted mean across the six tasks.}
  \label{tab:gm_overall}
  \small
  \setlength{\tabcolsep}{3pt}
  \renewcommand{\arraystretch}{1.15}
  \resizebox{\linewidth}{!}{%
    \begin{tabular}{@{}lc*{7}{r}@{}}
      \toprule
      Method & Metric & \shortstack{Hosting\\guests} & \shortstack{Tablecloth\\spreading} & \shortstack{Office-supply\\search} & \shortstack{Item\\retrieval} & Restocking & Cleaning & Overall \\
      \midrule
      Vanilla VLA & SR $\uparrow$ & 0 & 15 & 0 & 20 & 53 & 25 & 18.83 \\
       & TC $\uparrow$ & 48.20 & 58.33 & 18.05 & 81.16 & 62.50 & 65.83 & 55.68 \\
      \midrule
      Dual-system & SR $\uparrow$ & 18 & 25 & 32 & 40 & 58 & 60 & 38.83 \\
       & TC $\uparrow$ & 68.20 & 52.00 & 21.05 & 80.55 & 67.76 & 78.30 & 61.31 \\
      \midrule
      \textbf{Genie Master-Harness} & SR $\uparrow$ & 45 & 60 & 84 & 93 & 95 & 95 & 78.67 \\
       & TC $\uparrow$ & 84.54 & 76.75 & 89.80 & 96.67 & 96.05 & 94.44 & 89.71 \\
      \midrule
      Human Orchestration & SR $\uparrow$ & 50 & 55 & 95 & 95 & 96 & 95 & 81.00 \\
       & TC $\uparrow$ & 86.60 & 76.45 & 92.11 & 98.74 & 98.33 & 94.79 & 91.17 \\
      \bottomrule
    \end{tabular}%
  }
\end{table}

\textsc{Genie Master-Harness} achieves 78.67\% macro-averaged SR and 89.71\% mean TC, compared with 38.83\% and 61.31\% for Dual-system, and exceeds both automated baselines on every task. These results support the effectiveness of the complete workflow under matched policy-training conditions. With the same policies and tools, its overall performance approaches Human Orchestration; on tablecloth spreading, its observed SR and TC are both higher. The role of guidance is examined further in the controlled comparisons below.

\paragraph{Arriving tasks and multi-robot coordination.}
\label{sec:persistent_deployment_mj}
In addition to the complete-task comparison, we observe a 24-hour deployment in a real convenience store to examine how the harness organizes persistent work. Scheduled inspections identify follow-up manipulation needs, while customer orders introduce new retrieval tasks. The agent assigns work according to robot availability and capabilities, then uses physical feedback and retained task state to organize subsequent execution.

This process connects task generation, capability invocation, and continuity of work. For example, an inspection that identifies a shelf shortage creates a restocking task, whose outcome in turn informs subsequent work. Appendix~\ref{app:store_case_records} provides retrieval, restocking, and cleaning cases with observations, EEP guidance, visual prompts, and execution results. The task-level comparison quantifies performance, while these deployment records show how the framework organizes execution and coordination as tasks arrive.

\subsection{Capability Composition and Control Allocation}
\label{sec:capability_expansion}

EEP separates capability invocation from robot-specific implementation, allowing the agent to compose control tools and learned policies within one task workflow. We examine this composition through five cumulative configurations for fixed-location retrieval with matched product types and layouts. All configurations exclude navigation and use GPT-6 Astra as the agent. C3--C5 share the same policy checkpoint; C5 additionally changes responsibility for head and waist control.

\begin{table}[t]
  \centering
  \caption{Capability composition and retrieval performance. Each configuration is evaluated over 100 trials with randomized layouts. Checkmarks indicate available capabilities. Time is the mean duration of successful trials, including retries before success.}
  \label{tab:capability_expansion}
  \small
  \setlength{\tabcolsep}{3pt}
  \renewcommand{\arraystretch}{1.15}
  \resizebox{\linewidth}{!}{%
    \begin{tabular}{@{}lcccccrr@{}}
      \toprule
      Config. & \shortstack{Agent arm\\control (IK)} & \shortstack{Grasp and\\motion planning} & \shortstack{Guided\\policy} & \shortstack{Object\\reference} & \shortstack{Agent head/\\waist control} & \shortstack{SR (\%)\\$\uparrow$} & \shortstack{Time (s)\\$\downarrow$} \\
      \midrule
      C1 & $\checkmark$ & -- & -- & -- & -- & 25 & 2,143 \\
      C2 & $\checkmark$ & $\checkmark$ & -- & -- & -- & 40 & 681 \\
      C3 & $\checkmark$ & $\checkmark$ & $\checkmark$ & -- & -- & 83 & 32 \\
      C4 & $\checkmark$ & $\checkmark$ & $\checkmark$ & $\checkmark$ & -- & 94 & 16 \\
      C5 & $\checkmark$ & $\checkmark$ & $\checkmark$ & $\checkmark$ & $\checkmark$ & 97 & 14 \\
      \bottomrule
    \end{tabular}%
  }
\end{table}

C1 gives the agent direct arm control through inverse kinematics. C2 adds grasp proposals from AnyGrasp~\citep{fang2022anygrasp} and motion planning from cuRobo~\citep{sundaralingam2023curobo}. C3 introduces a guidance-trained policy conditioned on boxes drawn by the agent on historical observation frames. C4 supplies reference images from the product catalog and prioritizes them for target specification, generating a box when no suitable object reference is used; the two visual conditions need not be supplied together. C5 disables the policy's head and waist outputs and lets the agent control those joints directly.

Adding a learned policy conditioned on spatial guidance raises SR from 40\% in C2 to 83\% in C3; object references further raise it to 94\%. When the policy controls the head and waist freely, execution records show repeated hesitation and back-and-forth turning. Assigning those joints to the agent brings SR to 97\%. These results show how a common execution framework can combine complementary capabilities and allocate responsibilities between the agent and policy according to execution needs.

The cumulative comparison reflects changes in capability composition and control allocation; it does not isolate the contribution of each component. Durations are measured only over successful trials, whose subsets differ across configurations. Ratios of these durations therefore do not establish an overall speedup across all attempts.

\subsection{Policy Guidance and Unseen-Product Generalization}
\label{sec:unseen_product_generalization}

The capability-composition experiment indicates that a policy's ability to use task guidance affects execution. We further examine the correspondence between training and execution under the Guidance contract through object-reference conditioning and temporal-offset augmentation.

\paragraph{Object references and unseen products.}
We separately train text-only and EEP-guided policies and compare them on unseen products. Both receive observations, robot state, and task instructions. The latter additionally receives object references during training and uses agent-supplied references during execution. At each training scale, action demonstrations, training steps, and batch size are matched; only reference conditioning and its associated inputs differ. This comparison evaluates reference-conditioned training together with execution-time guidance.

Retrieval takes place at a fixed location without navigation. Policies are fine-tuned on 10, 30, or 1,000 stock-keeping units (SKUs); at each scale, each policy performs 25 unseen-product retrieval trials. At the 1,000-SKU scale, we additionally evaluate 25 seen products, with one trial per product in each of the seen and unseen sets.

\begin{figure}[t]
  \centering
  \includegraphics[width=\linewidth]{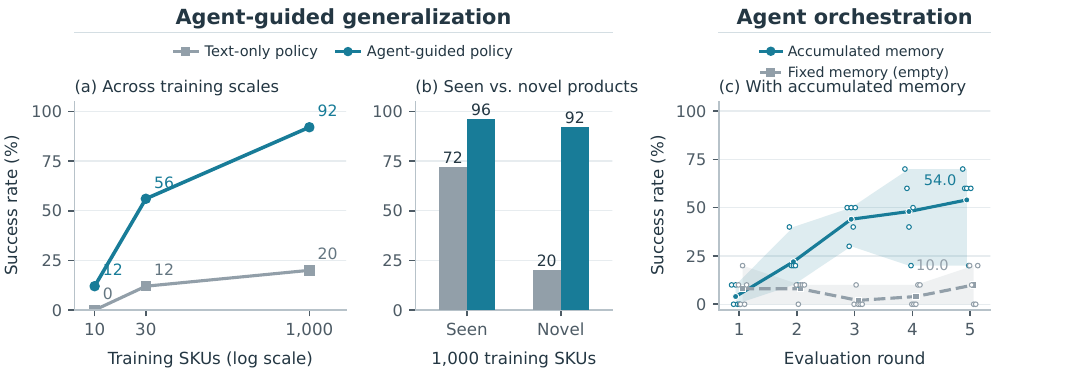}
  \caption{\textbf{Object-reference guidance and experience across repeated tasks.} \textbf{(a)} Unseen-product retrieval success across training SKU counts (log scale). \textbf{(b)} Seen- and unseen-product results after fine-tuning on 1,000 SKUs. Text-only and object-reference-conditioned policies are trained separately; each test set contains 25 trials per policy without navigation. \textbf{(c)} Success rate over five evaluation rounds with 20 trials per group per round, comparing accumulated memory with fixed empty memory.}
  \label{fig:generalization_and_orchestration}
\end{figure}

As the training set grows, unseen-product SR for the reference-guided policy rises from 12\% to 56\% and 92\%, compared with 0\%, 12\%, and 20\% for the text-only policy (Figure~\ref{fig:generalization_and_orchestration}(a)). At 1,000 SKUs, the reference-guided policy succeeds on 24/25 seen products (96\%) and 23/25 unseen products (92\%); the text-only policy succeeds on 18/25 (72\%) and 5/25 (20\%), respectively (Figure~\ref{fig:generalization_and_orchestration}(b)). The seen--unseen success gap narrows from 52 to 4 percentage points. These results show that reference-conditioned policies can use agent-supplied target appearance at execution time to manipulate products outside their fine-tuning set.

\paragraph{Historical guidance frames and current observations.}
Spatial cues are drawn on previously captured images, whereas the policy continuously receives new observations. To test whether training should cover this temporal gap, we remove temporal-offset augmentation while keeping the training data and other settings unchanged. Convenience-store retrieval success decreases by 9 percentage points. This supports varying the temporal position of spatial guidance frames during training to cover delayed and persistent guidance at deployment (Appendix~\ref{app:guidance_training}).

\subsection{How Execution Experience Informs Later Behavior}

Physical feedback and execution records obtained through EEP can also inform later assessment and task orchestration. We examine reflection for completion assessment and long-term memory across repeated rounds of task execution.

\paragraph{Completion assessment.}
We compare seven completion detectors before and after one round of context reflection to assess whether execution experience can improve subtask completion judgments by revising detector context. Completion-boundary assessment improves for six detectors and remains unchanged for one. This comparison measures judgment quality; metrics and configurations are provided in Appendix~\ref{app:detector_deployment}.

\paragraph{Task orchestration.}
\label{sec:memory_orchestration}
We use the office-supply search task to evaluate whether the harness can autonomously improve its orchestration through experience, evaluating five rounds in five batches of ten trials per group per round. Memory is consolidated between rounds; temporary memory is then cleared and long-term memory retained. We compare against a fixed-memory control with empty memory throughout evaluation, reporting success rates over all trials for both conditions.

Mean success rises from 4\% in the first round to 54\% in the fifth. Figure~\ref{fig:generalization_and_orchestration}(c) compares accumulated memory with the fixed-memory control, whose mean success rate remains low, between 2\% and 10\% across rounds. In rounds two through five, accumulated memory outperforms fixed memory in 19 of the 20 matched batch comparisons, with one tie. This comparison supports improved orchestration with retained execution experience on the evaluated tasks. For example, an earphone-case misidentification in the original office-supply study led the system to record the case's silver-white, round appearance and to recommend close-range verification under occlusion. These instructions are retained in the consolidated memory shown in Appendix~\ref{app:reflection_evidence_pending}.

\subsection{Applications and Evaluation in Simulation Benchmarks}
\label{sec:simulation_benchmarks}

We evaluate how \textsc{Genie Master-Harness} organizes standardized manipulation tasks in LIBERO-Pro and RoboDojo. Following the division of responsibilities in EEP, the Domain layer organizes task goals, subtasks, and workflows in both benchmarks. Observation, state, and action adaptation for each simulated robot correspond to the Embodiment layer. The agent invokes capabilities and supplies task guidance through EEP, while physical feedback informs progress assessment, subsequent execution, and recovery.

The two benchmarks assess the framework under different task conditions. LIBERO-Pro focuses on execution under positional changes and task perturbations. RoboDojo evaluates complex manipulation across generalization, memory, fine manipulation, long-horizon execution, and open-ended semantic understanding. We describe each execution configuration, evaluation protocol, and result below.

\subsubsection{LIBERO-Pro: Execution under Perturbations}

We evaluate LIBERO-Pro~\citep{zhou2025liberopro} on Spatial, Object, Goal, and LIBERO-10 under position-swap and task perturbations, using ten trials per task and condition. Execution uses a $\pi_{0.5}$ policy with agent-provided subtask guidance. The policy is trained with guidance on LIBERO-40, without LIBERO-90~\citep{liu2023libero}. Tables~\ref{tab:libero_pro} and~\ref{tab:libero_harness} list reported results for policy baselines and existing harnesses. An asterisk denotes six-condition coverage; other entries cover eight conditions.

\begin{table}[t]
  \centering
  \caption{Policy-baseline comparison on LIBERO-Pro. SR is reported as a percentage. L40 and L90 denote LIBERO-40 and LIBERO-90 fine-tuning data, respectively.}
  \label{tab:libero_pro}
  \small
  \begin{tabular}{@{}lcr@{}}
    \toprule
    Method & Fine-tuning data & SR (\%) $\uparrow$ \\
    \midrule
    OpenVLA & L40 & 0 \\
    $\pi_0$ & L40 & 0 \\
    X-VLA & L40 & 3.8 \\
    $\pi_{0.5}$ & L40 & 10.75 \\
    $\pi_{\mathrm{RLinf}}$ & L40 + L90 & 50.0 \\
    \textbf{Genie Master-Harness} & \textbf{L40} & \textbf{60.38} \\
    \bottomrule
  \end{tabular}
\end{table}

\begin{table}[t]
  \centering
  \caption{LIBERO-Pro harness results and changes from their respective baselines. SR is reported as a percentage; $\Delta$ is in percentage points. Methods marked with * cover six conditions; the others cover eight.}
  \label{tab:libero_harness}
  \small
  \setlength{\tabcolsep}{5pt}
  \begin{tabular}{@{}lcrrr@{}}
    \toprule
    Method & Fine-tuning data & Baseline SR & System SR $\uparrow$ & $\Delta$ \\
    \midrule
    CaP-X\textsuperscript{*} & -- & -- & 18.2 & -- \\
    Harness VLA (Codex) & L40 + L90 & 50.0 & 72.1 & +22.1 \\
    Harness VLA (CC) & L40 + L90 & 50.0 & \textbf{82.4} & +32.4 \\
    Pigey\textsuperscript{*} & L40 & 12.8 & 53.3 & +40.5 \\
    \textbf{Genie Master-Harness} & \textbf{L40} & \textbf{10.75} & \textbf{60.38} & \textbf{+49.6} \\
    \bottomrule
  \end{tabular}
\end{table}

\textsc{Genie Master-Harness} reaches 60.38\% SR, exceeding the listed policy baselines and improving by 49.6 percentage points over its base policy. This change includes the joint effects of guidance-conditioned policy training and agent execution, because the guided checkpoint differs from the baseline. Training data, base policies, and evaluation coverage also differ across harnesses. Their reported changes therefore describe their respective configurations, rather than directly isolating EEP's contribution. Appendix~\ref{app:libero_pro_details} provides the comparison on shared conditions.

\subsubsection{RoboDojo: Overall Performance on Complex Manipulation}

For the ARX-X5 dual-arm platform, we instantiate \textsc{Genie Master-Harness} by combining perception, planning, control tools, and an action policy into a unified execution workflow. Task programs organize manipulation and local recovery, and can transfer control to the action policy to continue from the current state. The agent uses execution feedback to revise operation sequences and capability cooperation. Appendix~\ref{app:robodojo_rsi} describes the framework implementation and recursive self-improvement (RSI) process.

This execution configuration achieves a five-dimensional mean SR of 56.42\% and an overall score of 61.90 on RoboDojo, compared with 50.35\% and 55.26 for PyRUA-Lean (Table~\ref{tab:robodojo_results}). Its fine-manipulation SR is 76.00\%, and its long-horizon SR is 53.50\%. These results characterize the complete execution configuration in this task domain. Detailed framework definitions and the RSI process are provided in Appendix~\ref{app:robodojo_rsi}.

\begin{table}[t]
  \centering
  \caption{RoboDojo simulation results. All columns except Score report SR (\%); Score measures task progress. Parentheses indicate task counts. Overall SR equally weights the five dimensions; Generalization includes standard and randomized scenarios. Twenty comparison methods are selected by overall score from the \href{https://robodojo-benchmark.com/leaderboard\#news}{official leaderboard}, while our results come from the authors' evaluation summary. Bold marks the best value among the listed methods.}
  \label{tab:robodojo_results}
  \small
  \setlength{\tabcolsep}{4pt}
  \renewcommand{\arraystretch}{1.12}
  \resizebox{\linewidth}{!}{%
    \begin{tabular}{@{}lrrrrrrr@{}}
      \toprule
      Method & Memory & Precision & Open & Generalization & Long-Horizon & \multicolumn{2}{c}{Overall} \\
      \cmidrule(l){7-8}
       & (6) & (8) & (8) & (12) & (8) & SR & Score \\
      \midrule
      \multicolumn{8}{@{}l}{\textit{Agent-based systems}} \\
      PyRUA-Lean & 68.33 & 38.25 & \textbf{58.25} & \textbf{43.17} & 43.75 & 50.35 & 55.26 \\
      HexaShell-Preview & \textbf{81.00} & 32.00 & 55.25 & 34.50 & 31.50 & 46.85 & 53.18 \\
      WorldScape-R$^{2}$SI & 63.67 & 15.50 & 47.50 & 35.83 & 34.25 & 39.35 & 46.58 \\
      EmbodiedEvo & 76.67 & 16.25 & 49.25 & 30.83 & 21.75 & 38.95 & 45.08 \\
      PhysicalRSI & 46.56 & 32.50 & 24.92 & 15.62 & 37.33 & 31.38 & 36.27 \\
      GPT-6-Astra & 38.67 & 4.00 & 31.00 & 30.50 & 8.25 & 22.48 & 28.97 \\
      \midrule
      \multicolumn{8}{@{}l}{\textit{World Action Models}} \\
      VPP2 & 55.56 & 35.17 & 4.08 & 29.50 & 37.00 & 32.26 & 39.26 \\
      Awomo-0.5 & 41.22 & 33.50 & 22.92 & 23.84 & 26.75 & 29.64 & 35.34 \\
      VPP2-Preview & 50.33 & 25.58 & 5.42 & 24.62 & 22.17 & 25.62 & 31.40 \\
      InternW0-$\Delta$ & 34.00 & 23.25 & 10.17 & 22.78 & 29.33 & 23.91 & 30.77 \\
      Liber-0 Lite & 35.44 & 31.08 & 2.58 & 19.11 & 32.92 & 24.23 & 29.24 \\
      MachEmbodied-U0 & 6.67 & 16.67 & 3.17 & 8.78 & 22.25 & 11.51 & 17.78 \\
      OpenWAM-$\alpha$ & 9.11 & 9.25 & 1.08 & 14.83 & 25.33 & 11.92 & 17.18 \\
      \midrule
      \multicolumn{8}{@{}l}{\textit{Hybrid policy systems}} \\
      Liber-0 Preview & 37.33 & 33.17 & 5.33 & 18.61 & 33.17 & 25.52 & 30.74 \\
      ME-Brain-1.0 & 22.78 & 15.92 & 5.33 & 15.34 & 20.58 & 15.99 & 21.67 \\
      \midrule
      \multicolumn{8}{@{}l}{\textit{VLA models}} \\
      Simate-beta & 33.00 & 26.92 & 8.50 & 27.95 & 43.42 & 27.96 & 33.95 \\
      Rex-M1 Preview & 48.22 & 23.83 & 6.08 & 26.05 & 33.00 & 27.44 & 33.79 \\
      DM0.5 & 47.44 & 16.75 & 2.08 & 10.95 & 19.50 & 19.34 & 24.90 \\
      GalaxeaVLA (G0.5) & 7.33 & 20.42 & 1.58 & 12.83 & 32.25 & 14.88 & 20.23 \\
      Xiaomi-Robotics-1 & 6.56 & 18.83 & 3.58 & 17.00 & 23.67 & 13.93 & 20.07 \\
      \midrule
      \rowcolor{memoryHeader}
      Genie Master-Harness & 63.67 & \textbf{76.00} & 55.25 & 33.67 & \textbf{53.50} & \textbf{56.42} & \textbf{61.90} \\
      \bottomrule
    \end{tabular}%
  }
\end{table}

\section{Limitations}

\textsc{Genie Master-Harness} remains limited by action-policy competence and guidance quality. Mistaking an unfinished operation for success can advance a task prematurely, whereas overly conservative detection can delay progress. Tightly synchronized manipulation still requires local controllers or coordinated policies. Incorrect or stale memories can affect later decisions, motivating provenance tracking together with regression checks and rollback. The fluctuations across office-supply search rounds also show that accumulating experience does not guarantee improvement in every round. Broader evaluation across tasks, environments, and robot platforms is needed to further assess the scope of these findings.

\section{Conclusion}

\textsc{Genie Master-Harness} connects frontier-agent reasoning to robot execution that responds to environmental change, supporting persistent multi-robot work. EEP's bidirectional interface links capability invocation, policy guidance, and physical feedback, allowing the agent to adjust subsequent actions from execution outcomes. Co-designing the guidance interface and policy training makes agent-acquired task context usable during manipulation. Retained task state supports multi-robot coordination and resumption after interruptions, while asynchronous reflection and memory allow execution experience to inform later decisions. These results provide a basis for more reliable and broadly applicable robotic systems.

\bibliography{iclr2027_conference}
\bibliographystyle{iclr2027_conference}

\clearpage
\appendix
\counterwithin{table}{section}
\renewcommand{\thetable}{\Alph{section}\arabic{table}}
\counterwithin{figure}{section}
\renewcommand{\thefigure}{\Alph{section}\arabic{figure}}

\section{EEP Implementation and Recursive Self-Improvement in RoboDojo}
\label{app:robodojo_rsi}

In RoboDojo, \textsc{Genie Master-Harness} uses executable task programs to organize perception, manipulation, progress checks, and recovery through EEP. A coding agent develops these programs using repository access, code execution, and evaluation tools. It constructs an initial solution from the task requirements and available capabilities, runs that solution, examines failures, and proposes revisions to decisions implicated by the execution records. Subsequent episodes execute the retained version, while the records of successful and unsuccessful revisions inform further development.

This appendix follows one iteration from task definition to a retained program. We first explain what the agent writes and how that program controls the robot, then describe how execution records lead to a tested revision. Humans specify objectives, permitted information, evaluation budgets, and acceptance rules, and authorize final acceptance and integration; the agent performs diagnosis, implementation, and tool-based validation within those conditions.

\begin{figure}[!htbp]
  \centering
  \resizebox{\linewidth}{!}{%
\begin{tikzpicture}[x=1pt,y=-1pt,line cap=round,line join=round]
\path[use as bounding box] (0,0) rectangle (764,510);
\definecolor{rsiink}{HTML}{253746}
\definecolor{rsimuted}{HTML}{526777}
\definecolor{rsiborder}{HTML}{C8D2DA}
\definecolor{rsiblue}{HTML}{176B96}
\definecolor{rsipurple}{HTML}{78519A}
\definecolor{rsigold}{HTML}{9A5C12}
\definecolor{rsigreen}{HTML}{127265}
\definecolor{rsiwhite}{HTML}{FFFFFF}
\definecolor{rsibluebg}{HTML}{F0F7FB}
\definecolor{rsipurplebg}{HTML}{F7F3FA}
\definecolor{rsigoldbg}{HTML}{FCF7ED}
\definecolor{rsigreenbg}{HTML}{EEF7F4}
\definecolor{rsigraybg}{HTML}{F7F9FB}
\definecolor{rsiline}{HTML}{718393}
\definecolor{rsisoftgreen}{HTML}{DCEEE7}
\node[anchor=base west,inner sep=0pt,text=rsiink,font={\sffamily\fontsize{18}{21.2}\selectfont\bfseries},rotate=0] at (20,23) {Recursive self-improvement through EEP};
\node[anchor=base west,inner sep=0pt,text=rsimuted,font={\sffamily\fontsize{12.2}{14.4}\selectfont},rotate=0] at (20,42) {Genie Master-Harness  |  RoboDojo task development};
\path[line width=1.0pt,draw=rsiborder,fill=rsibluebg,rounded corners=10pt] (20,77) rectangle (231,222);
\draw[line width=0.7pt,draw=rsiborder,fill=none] (34,124) -- (217,124);
\path[line width=1pt,draw=none,fill=rsiblue] (36,77) circle (9);
\node[anchor=base,inner sep=0pt,text=rsiwhite,font={\sffamily\fontsize{11.4}{13.5}\selectfont\bfseries},rotate=0] at (36,80.9) {1};
\path[line width=1.3pt,draw=rsiblue,fill=none,rounded corners=3pt] (35,93) rectangle (60,115);
\draw[line width=1pt,draw=rsiblue,fill=none] (35,99) -- (60,99);
\path[line width=1pt,draw=none,fill=rsiblue] (39,96) circle (0.7);
\path[line width=1pt,draw=none,fill=rsiblue] (42,96) circle (0.7);
\draw[line width=1.4pt,draw=rsiblue,fill=none] (43,104) -- (40,107) -- (43,110);
\draw[line width=1.4pt,draw=rsiblue,fill=none] (52,104) -- (55,107) -- (52,110);
\draw[line width=1.1pt,draw=rsiblue,fill=none] (49,103) -- (46,111);
\node[anchor=base west,inner sep=0pt,text=rsiblue,font={\sffamily\fontsize{14.7}{17.3}\selectfont\bfseries},rotate=0] at (71,109) {Build initial program};
\node[anchor=base west,inner sep=0pt,text=rsiink,font={\sffamily\fontsize{12.6}{14.9}\selectfont},rotate=0] at (36,145) {Task goal + constraints};
\node[anchor=base west,inner sep=0pt,text=rsiink,font={\sffamily\fontsize{12.6}{14.9}\selectfont},rotate=0] at (36,166) {Robot interface};
\node[anchor=base west,inner sep=0pt,text=rsiink,font={\sffamily\fontsize{12.6}{14.9}\selectfont},rotate=0] at (36,187) {Available tools};
\path[line width=1pt,draw=none,fill=rsiwhite,rounded corners=4pt] (34,194) rectangle (217,215);
\node[anchor=base,inner sep=0pt,text=rsiblue,font={\sffamily\fontsize{12.0}{14.2}\selectfont\bfseries},rotate=0] at (125.5,208.7) {Executable program};
\path[line width=1.0pt,draw=rsiborder,fill=rsibluebg,rounded corners=10pt] (260,77) rectangle (471,222);
\draw[line width=0.7pt,draw=rsiborder,fill=none] (274,124) -- (457,124);
\path[line width=1pt,draw=none,fill=rsiblue] (276,77) circle (9);
\node[anchor=base,inner sep=0pt,text=rsiwhite,font={\sffamily\fontsize{11.4}{13.5}\selectfont\bfseries},rotate=0] at (276,80.9) {2};
\draw[line width=1.4pt,draw=rsiblue,fill=none] (275,115) -- (292,115);
\draw[line width=2.7pt,draw=rsiblue,fill=none] (281,114) -- (281,107) -- (291,99) -- (299,105);
\path[line width=1.2pt,draw=rsiblue,fill=rsiwhite] (281,107) circle (2.6);
\path[line width=1.2pt,draw=rsiblue,fill=rsiwhite] (291,99) circle (2.6);
\draw[line width=1.3pt,draw=rsiblue,fill=none] (299,105) -- (300,109) -- (296,112);
\draw[line width=1.3pt,draw=rsiblue,fill=none] (299,105) -- (304,105) -- (306,109);
\node[anchor=base west,inner sep=0pt,text=rsiblue,font={\sffamily\fontsize{14.7}{17.3}\selectfont\bfseries},rotate=0] at (311,109) {Execute via EEP};
\node[anchor=base,inner sep=0pt,text=rsimuted,font={\sffamily\fontsize{12.0}{14.2}\selectfont},rotate=0] at (365.5,140) {Tools / optional action policy};
\path[line width=1.25pt,draw=rsiblue,fill=none,rounded corners=3pt] (281,152) rectangle (306,169);
\path[line width=1.1pt,draw=rsiblue,fill=none,rounded corners=1pt] (286,148) rectangle (295,152);
\path[line width=1.3pt,draw=rsiblue,fill=none] (294,160) circle (5);
\draw[line width=1.4pt,draw=rsiblue,fill=none] (355.0,166.8) -- (370.3,166.8);
\draw[line width=2.7pt,draw=rsiblue,fill=none] (360.4,165.9) -- (360.4,159.6) -- (369.4,152.4) -- (376.6,157.8);
\path[line width=1.2pt,draw=rsiblue,fill=rsiwhite] (360.4,159.6) circle (2.3400000000000003);
\path[line width=1.2pt,draw=rsiblue,fill=rsiwhite] (369.4,152.4) circle (2.3400000000000003);
\draw[line width=1.3pt,draw=rsiblue,fill=none] (376.6,157.8) -- (377.5,161.4) -- (373.9,164.1);
\draw[line width=1.3pt,draw=rsiblue,fill=none] (376.6,157.8) -- (381.1,157.8) -- (382.9,161.4);
\path[line width=1.3pt,draw=rsiblue,fill=none,rounded corners=3pt] (427,148) rectangle (449,171);
\draw[line width=1.6pt,draw=rsiblue,fill=none] (432,159.8) -- (435.8,163.6) -- (443.4,156);
\draw[line width=1.2pt,draw=rsiblue,fill=none] (311,159) -- (342,159);
\path[line width=1pt,draw=none,fill=rsiblue] (342.00,159.00) -- (338.00,160.92) -- (338.00,157.08) -- cycle;
\draw[line width=1.2pt,draw=rsiblue,fill=none] (389,159) -- (418,159);
\path[line width=1pt,draw=none,fill=rsiblue] (418.00,159.00) -- (414.00,160.92) -- (414.00,157.08) -- cycle;
\node[anchor=base,inner sep=0pt,text=rsiink,font={\sffamily\fontsize{11.6}{13.7}\selectfont},rotate=0] at (294,183) {Observe};
\node[anchor=base,inner sep=0pt,text=rsiink,font={\sffamily\fontsize{11.6}{13.7}\selectfont},rotate=0] at (369,183) {Act};
\node[anchor=base,inner sep=0pt,text=rsiink,font={\sffamily\fontsize{11.6}{13.7}\selectfont},rotate=0] at (438,183) {Check};
\draw[line width=1.05pt,draw=rsiblue,fill=none] (438,188) -- (438,198) -- (294,198) -- (294,188);
\path[line width=1pt,draw=none,fill=rsiblue] (294.00,188.00) -- (295.73,191.60) -- (292.27,191.60) -- cycle;
\path[line width=1pt,draw=none,fill=rsibluebg] (325,190) rectangle (410,205);
\node[anchor=base,inner sep=0pt,text=rsiblue,font={\sffamily\fontsize{10.6}{12.5}\selectfont},rotate=0] at (367.5,201) {Physical feedback};
\node[anchor=base,inner sep=0pt,text=rsiblue,font={\sffamily\fontsize{12.0}{14.2}\selectfont\bfseries},rotate=0] at (365.5,215) {Traces + task outcomes};
\path[line width=1.0pt,draw=rsiborder,fill=rsipurplebg,rounded corners=10pt] (500,77) rectangle (711,222);
\draw[line width=0.7pt,draw=rsiborder,fill=none] (514,124) -- (697,124);
\path[line width=1pt,draw=none,fill=rsipurple] (516,77) circle (9);
\node[anchor=base,inner sep=0pt,text=rsiwhite,font={\sffamily\fontsize{11.4}{13.5}\selectfont\bfseries},rotate=0] at (516,80.9) {3};
\path[line width=1.6pt,draw=rsipurple,fill=none] (525,103) circle (9);
\draw[line width=2pt,draw=rsipurple,fill=none] (532,110) -- (540,118);
\draw[line width=1.15pt,draw=rsipurple,fill=none] (520,106) -- (523,101) -- (526,105) -- (530,99);
\node[anchor=base west,inner sep=0pt,text=rsipurple,font={\sffamily\fontsize{14.7}{17.3}\selectfont\bfseries},rotate=0] at (551,109) {Diagnose failures};
\node[anchor=base west,inner sep=0pt,text=rsiink,font={\sffamily\fontsize{12.6}{14.9}\selectfont},rotate=0] at (516,145) {Group similar failures};
\node[anchor=base west,inner sep=0pt,text=rsiink,font={\sffamily\fontsize{12.6}{14.9}\selectfont},rotate=0] at (516,166) {Form a causal hypothesis};
\node[anchor=base west,inner sep=0pt,text=rsiink,font={\sffamily\fontsize{12.6}{14.9}\selectfont},rotate=0] at (516,187) {Test the hypothesis};
\path[line width=1pt,draw=none,fill=rsiwhite,rounded corners=4pt] (514,194) rectangle (697,215);
\node[anchor=base,inner sep=0pt,text=rsipurple,font={\sffamily\fontsize{12.0}{14.2}\selectfont\bfseries},rotate=0] at (605.5,208.7) {Supported hypothesis};
\path[line width=1.0pt,draw=rsiborder,fill=rsipurplebg,rounded corners=10pt] (500,274) rectangle (711,419);
\draw[line width=0.7pt,draw=rsiborder,fill=none] (514,321) -- (697,321);
\path[line width=1pt,draw=none,fill=rsipurple] (516,274) circle (9);
\node[anchor=base,inner sep=0pt,text=rsiwhite,font={\sffamily\fontsize{11.4}{13.5}\selectfont\bfseries},rotate=0] at (516,277.9) {4};
\draw[line width=1.3pt,draw=rsipurple,fill=none] (519,293) -- (519,311) -- (535,311);
\draw[line width=1.1pt,draw=rsipurple,fill=none] (524,294) -- (536,294);
\draw[line width=1.1pt,draw=rsipurple,fill=none] (524,299) -- (531,299);
\path[line width=1.3pt,draw=rsipurple,fill=rsiwhite] (527.00,312.00) -- (529.00,307.00) -- (540.00,296.00) -- (543.00,299.00) -- (532.00,310.00) -- cycle;
\draw[line width=1pt,draw=rsipurple,fill=none] (538,298) -- (541,301);
\node[anchor=base west,inner sep=0pt,text=rsipurple,font={\sffamily\fontsize{14.7}{17.3}\selectfont\bfseries},rotate=0] at (551,306) {Revise program};
\node[anchor=base west,inner sep=0pt,text=rsiink,font={\sffamily\fontsize{12.6}{14.9}\selectfont},rotate=0] at (516,342) {Perception rules};
\node[anchor=base west,inner sep=0pt,text=rsiink,font={\sffamily\fontsize{12.6}{14.9}\selectfont},rotate=0] at (516,363) {Action sequence + recovery};
\node[anchor=base west,inner sep=0pt,text=rsiink,font={\sffamily\fontsize{12.6}{14.9}\selectfont},rotate=0] at (516,384) {Policy handoff conditions};
\path[line width=1pt,draw=none,fill=rsiwhite,rounded corners=4pt] (514,391) rectangle (697,412);
\node[anchor=base,inner sep=0pt,text=rsipurple,font={\sffamily\fontsize{12.0}{14.2}\selectfont\bfseries},rotate=0] at (605.5,405.7) {Candidate + expected effect};
\path[line width=1.0pt,draw=rsiborder,fill=rsigoldbg,rounded corners=10pt] (260,274) rectangle (471,419);
\draw[line width=0.7pt,draw=rsiborder,fill=none] (274,321) -- (457,321);
\path[line width=1pt,draw=none,fill=rsigold] (276,274) circle (9);
\node[anchor=base,inner sep=0pt,text=rsiwhite,font={\sffamily\fontsize{11.4}{13.5}\selectfont\bfseries},rotate=0] at (276,277.9) {5};
\path[line width=1.3pt,draw=rsigold,fill=none,rounded corners=2pt] (275,290) rectangle (285,314);
\path[line width=1.3pt,draw=rsigold,fill=none,rounded corners=2pt] (291,290) rectangle (301,314);
\path[line width=1pt,draw=none,fill=rsigold] (277,306) rectangle (279,312);
\path[line width=1pt,draw=none,fill=rsigold] (281,302) rectangle (283,312);
\path[line width=1pt,draw=none,fill=rsigold] (293,302) rectangle (295,312);
\path[line width=1pt,draw=none,fill=rsigold] (297,297) rectangle (299,312);
\node[anchor=base west,inner sep=0pt,text=rsigold,font={\sffamily\fontsize{14.7}{17.3}\selectfont\bfseries},rotate=0] at (311,306) {Validate candidate};
\path[line width=1pt,draw=none,fill=rsiwhite,rounded corners=4pt] (276,333) rectangle (346,354);
\node[anchor=base,inner sep=0pt,text=rsigold,font={\sffamily\fontsize{12.1}{14.3}\selectfont\bfseries},rotate=0] at (311,348) {Parent};
\path[line width=1pt,draw=none,fill=rsiwhite,rounded corners=4pt] (381,333) rectangle (455,354);
\node[anchor=base,inner sep=0pt,text=rsigold,font={\sffamily\fontsize{12.1}{14.3}\selectfont\bfseries},rotate=0] at (418,348) {Candidate};
\draw[line width=1.2pt,draw=rsigold,fill=none] (353,343.5) -- (374,343.5);
\path[line width=1pt,draw=none,fill=rsigold] (374.00,343.50) -- (370.00,345.42) -- (370.00,341.58) -- cycle;
\path[line width=1pt,draw=none,fill=rsigold] (353.00,343.50) -- (357.00,341.58) -- (357.00,345.42) -- cycle;
\node[anchor=base west,inner sep=0pt,text=rsiink,font={\sffamily\fontsize{12.3}{14.5}\selectfont},rotate=0] at (276,374) {Matched layouts + budgets};
\node[anchor=base west,inner sep=0pt,text=rsiink,font={\sffamily\fontsize{12.3}{14.5}\selectfont},rotate=0] at (276,395) {Task outcomes + regressions};
\draw[line width=1.0pt,draw=rsigold,fill=none] (286,405) -- (278,405) -- (278,411) -- (286,411) -- (286,405);
\path[line width=1pt,draw=none,fill=rsigold] (286.00,405.00) -- (287.44,408.00) -- (284.56,408.00) -- cycle;
\node[anchor=base west,inner sep=0pt,text=rsigold,font={\sffamily\fontsize{11.4}{13.5}\selectfont},rotate=0] at (294,412) {Unclear: repeat comparison};
\path[line width=1.0pt,draw=rsiborder,fill=rsigreenbg,rounded corners=10pt] (20,274) rectangle (231,419);
\draw[line width=0.7pt,draw=rsiborder,fill=none] (34,321) -- (217,321);
\path[line width=1pt,draw=none,fill=rsigreen] (36,274) circle (9);
\node[anchor=base,inner sep=0pt,text=rsiwhite,font={\sffamily\fontsize{11.4}{13.5}\selectfont\bfseries},rotate=0] at (36,277.9) {6};
\draw[line width=1.4pt,draw=rsigreen,fill=none] (39,293) -- (39,313);
\draw[line width=1.4pt,draw=rsigreen,fill=none] (39,302) -- (55,302) -- (55,293);
\path[line width=1.3pt,draw=rsigreen,fill=rsiwhite] (39,293) circle (3);
\path[line width=1.3pt,draw=rsigreen,fill=rsiwhite] (39,313) circle (3);
\path[line width=1.3pt,draw=rsigreen,fill=rsiwhite] (55,293) circle (3);
\draw[line width=1.6pt,draw=rsigreen,fill=none] (48,310.0) -- (51.0,313.0) -- (57.0,307);
\node[anchor=base west,inner sep=0pt,text=rsigreen,font={\sffamily\fontsize{14.7}{17.3}\selectfont\bfseries},rotate=0] at (71,306) {Select next version};
\node[anchor=base west,inner sep=0pt,text=rsimuted,font={\sffamily\fontsize{12.0}{14.2}\selectfont},rotate=0] at (36,342) {Review + human acceptance};
\path[line width=1pt,draw=none,fill=rsisoftgreen,rounded corners=4pt] (34,351) rectangle (217,374);
\draw[line width=1.6pt,draw=rsigreen,fill=none] (42,361.0) -- (45.0,364.0) -- (51.0,358);
\node[anchor=base west,inner sep=0pt,text=rsigreen,font={\sffamily\fontsize{12.6}{14.9}\selectfont\bfseries},rotate=0] at (59,367) {Accepted: candidate};
\path[line width=1pt,draw=none,fill=rsiwhite,rounded corners=4pt] (34,380) rectangle (217,403);
\draw[line width=1.2pt,draw=rsimuted,fill=none] (43,388) -- (50,395) -- (43,395);
\node[anchor=base west,inner sep=0pt,text=rsiink,font={\sffamily\fontsize{12.5}{14.8}\selectfont},rotate=0] at (59,396) {Rejected: keep parent};
\node[anchor=base,inner sep=0pt,text=rsigreen,font={\sffamily\fontsize{11.3}{13.3}\selectfont\bfseries},rotate=0] at (125.5,414) {Retained program};
\draw[line width=1.7pt,draw=rsiblue,fill=none] (233,155) -- (257,155);
\path[line width=1pt,draw=none,fill=rsiblue] (257.00,155.00) -- (251.50,157.64) -- (251.50,152.36) -- cycle;
\draw[line width=1.7pt,draw=rsipurple,fill=none] (473,155) -- (497,155);
\path[line width=1pt,draw=none,fill=rsipurple] (497.00,155.00) -- (491.50,157.64) -- (491.50,152.36) -- cycle;
\draw[line width=1.7pt,draw=rsipurple,fill=none] (605.5,224) -- (605.5,271);
\path[line width=1pt,draw=none,fill=rsipurple] (605.50,271.00) -- (602.86,265.50) -- (608.14,265.50) -- cycle;
\node[anchor=base west,inner sep=0pt,text=rsipurple,font={\sffamily\fontsize{11.7}{13.8}\selectfont},rotate=0] at (617,251) {Supported};
\draw[line width=1.7pt,draw=rsipurple,fill=none] (498,347) -- (474,347);
\path[line width=1pt,draw=none,fill=rsipurple] (474.00,347.00) -- (479.50,344.36) -- (479.50,349.64) -- cycle;
\draw[line width=1.7pt,draw=rsigold,fill=none] (258,347) -- (234,347);
\path[line width=1pt,draw=none,fill=rsigold] (234.00,347.00) -- (239.50,344.36) -- (239.50,349.64) -- cycle;
\draw[line width=1.9pt,draw=rsigreen,fill=none] (125.5,272) -- (125.5,246) -- (365.5,246) -- (365.5,225);
\path[line width=1pt,draw=none,fill=rsigreen] (365.50,225.00) -- (368.14,230.50) -- (362.86,230.50) -- cycle;
\path[line width=1pt,draw=none,fill=rsiwhite] (184,236) rectangle (309,255);
\node[anchor=base,inner sep=0pt,text=rsigreen,font={\sffamily\fontsize{12.8}{15.1}\selectfont\bfseries},rotate=0] at (246.5,249) {Next execution};
\draw[line width=1.2pt,draw=rsipurple,fill=none] (671,75) -- (671,62) -- (562,62) -- (562,75);
\path[line width=1pt,draw=none,fill=rsipurple] (562.00,75.00) -- (560.08,71.00) -- (563.92,71.00) -- cycle;
\node[anchor=base,inner sep=0pt,text=rsipurple,font={\sffamily\fontsize{11.5}{13.6}\selectfont},rotate=0] at (617,54) {Refuted: revisit};
\path[line width=0.9pt,draw=rsiborder,fill=rsigreenbg,rounded corners=7pt] (20,455) rectangle (711,488);
\path[line width=1.1pt,draw=rsigreen,fill=none,rounded corners=2pt] (37,460) rectangle (54,480);
\path[line width=1.2pt,draw=rsigreen,fill=rsigreenbg,rounded corners=2pt] (33,463) rectangle (50,483);
\draw[line width=1pt,draw=rsigreen,fill=none] (37,468) -- (46,468);
\draw[line width=1pt,draw=rsigreen,fill=none] (37,473) -- (46,473);
\draw[line width=1pt,draw=rsigreen,fill=none] (37,478) -- (46,478);
\node[anchor=base west,inner sep=0pt,text=rsigreen,font={\sffamily\fontsize{13.1}{15.5}\selectfont\bfseries},rotate=0] at (65,476) {Experience record};
\node[anchor=base west,inner sep=0pt,text=rsiink,font={\sffamily\fontsize{12.5}{14.8}\selectfont},rotate=0] at (225,476) {Traces  |  hypotheses  |  comparisons  |  lessons};
\draw[line width=1.1pt,draw=rsigreen,fill=none,dash pattern=on 3pt off 3pt] (365.5,421) -- (365.5,452);
\path[line width=1pt,draw=none,fill=rsigreen] (365.50,452.00) -- (363.58,448.00) -- (367.42,448.00) -- cycle;
\node[anchor=base west,inner sep=0pt,text=rsigreen,font={\sffamily\fontsize{11.8}{13.9}\selectfont},rotate=0] at (378,442) {All outcomes};
\draw[line width=1.1pt,draw=rsigreen,fill=none,dash pattern=on 3pt off 3pt] (125.5,421) -- (125.5,452);
\path[line width=1pt,draw=none,fill=rsigreen] (125.50,452.00) -- (123.58,448.00) -- (127.42,448.00) -- cycle;
\node[anchor=base west,inner sep=0pt,text=rsigreen,font={\sffamily\fontsize{11.8}{13.9}\selectfont},rotate=0] at (138,442) {Decision};
\draw[line width=1.1pt,draw=rsigreen,fill=none,dash pattern=on 3pt off 3pt] (713,156) -- (736,156) -- (736,471.5) -- (714,471.5);
\path[line width=1pt,draw=none,fill=rsigreen] (714.00,471.50) -- (718.00,469.58) -- (718.00,473.42) -- cycle;
\path[line width=1pt,draw=none,fill=rsigreen] (713.00,156.00) -- (717.00,154.08) -- (717.00,157.92) -- cycle;
\node[anchor=base,inner sep=0pt,text=rsigreen,font={\sffamily\fontsize{11.8}{13.9}\selectfont},rotate=90] at (753,314) {Record / reuse};
\draw[line width=1.5pt,draw=rsiline,fill=none] (22,502) -- (44,502);
\node[anchor=base west,inner sep=0pt,text=rsimuted,font={\sffamily\fontsize{11}{13.0}\selectfont},rotate=0] at (51,506) {Execution / revision};
\draw[line width=1.1pt,draw=rsigreen,fill=none,dash pattern=on 3pt off 3pt] (225,502) -- (247,502);
\node[anchor=base west,inner sep=0pt,text=rsimuted,font={\sffamily\fontsize{11}{13.0}\selectfont},rotate=0] at (254,506) {Evidence retention / reuse};
\node[anchor=base east,inner sep=0pt,text=rsimuted,font={\sffamily\fontsize{10.6}{12.5}\selectfont},rotate=0] at (711,506) {New episode context; persistent versions and records};
\end{tikzpicture}
  }
  \caption{Recursive self-improvement in RoboDojo through EEP. The coding agent constructs a task program, executes it, diagnoses observed failures, and tests candidate revisions. Validation reruns parent and candidate through the same execution framework on matched task conditions; unclear comparisons require further evidence. Following review and final human acceptance, the next episode uses either the accepted candidate or the retained parent. Execution traces, tested hypotheses, comparisons, and decisions remain available for later diagnosis, including those from rejected revisions.}
  \label{fig:rsi_workflow}
\end{figure}
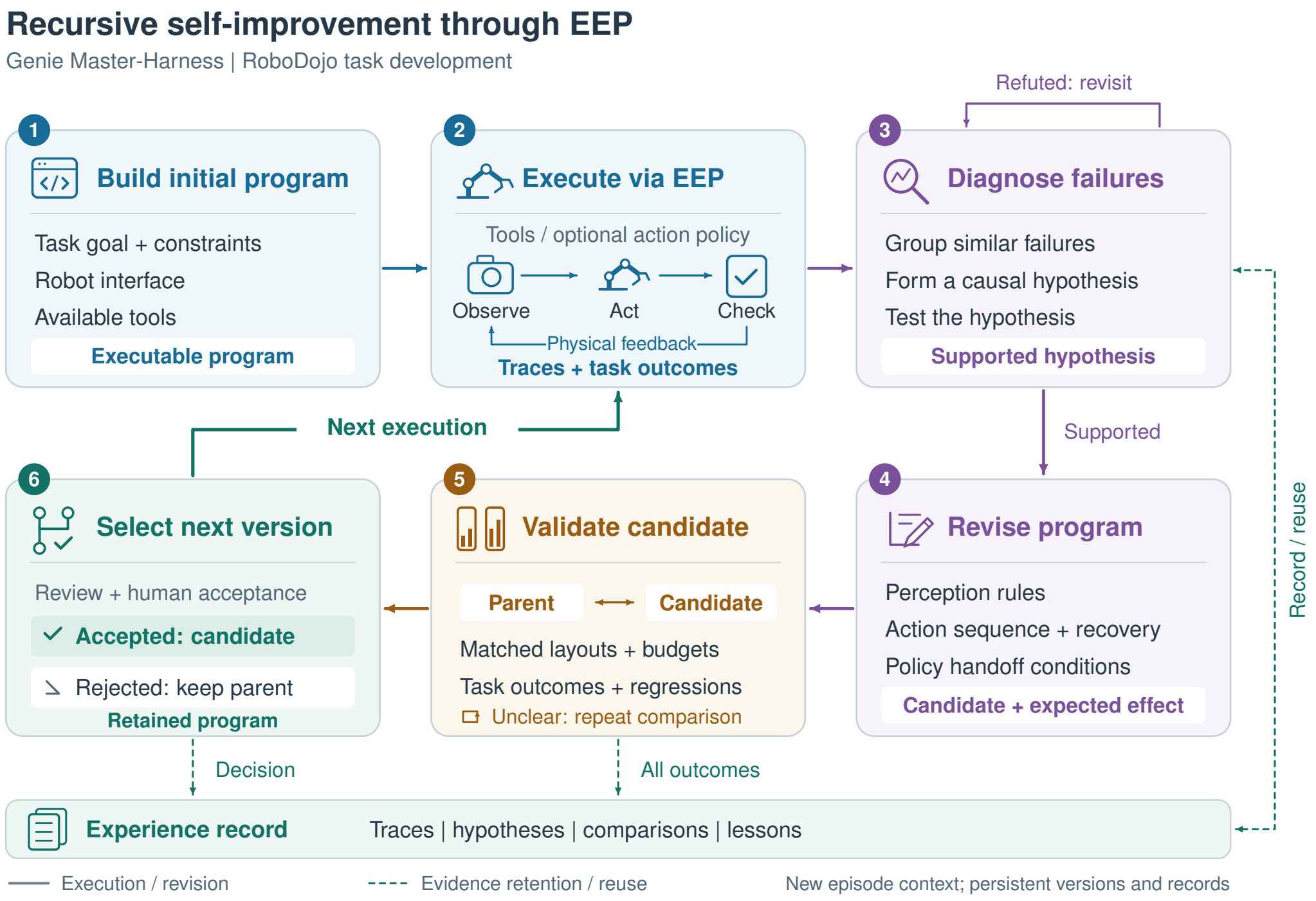

Figure~\ref{fig:rsi_workflow} summarizes the execution loop, candidate validation, and the reuse of retained programs and development records.

\subsection{Task Definition and Initial Program Construction}
\label{app:rsi_task_integration}

Development begins with a task instruction, the robot's observation and action interfaces, the available capability library, and the task's control-step budget. The agent either creates a new task program or continues from an existing version. In the EEP implementation, the Domain layer organizes the task procedure, while the Embodiment layer adapts its operations to the ARX-X5 dual-arm robot. Task selection loads the corresponding program; observations determine which objects it manipulates and how the procedure proceeds.

The program receives RGB images from the head and two wrist cameras, joint angles, gripper readings, end-effector poses, and the instruction. These are accessed through \texttt{ctx.rgb}, \texttt{ctx.q}, \texttt{ctx.g}, \texttt{ctx.ee}, and \texttt{ctx.instruction}. Camera and kinematic helpers support geometric calculations; motion helpers such as \texttt{move}, \texttt{goto}, \texttt{grip}, \texttt{hold}, and \texttt{move\_joints} produce control sequences. Task-specific perception and operation routines build on these shared capabilities. The runtime supplies robot observations; target locations and object relations must be estimated by the program.

The agent translates the goal into stages with explicit dependencies. For each stage, it specifies the target, the arm and operation to use, the observations needed to check progress, and the response to an unsuccessful attempt. Consider \texttt{cover\_blocks}: the robot must first cover three colored blocks from left to right, then uncover them in red, green, and blue order. The program must identify the blocks and cups, retain the initial color--position correspondence, move the cups in the required order, and use the stored correspondence after the blocks become occluded. This decomposition identifies both the operations to implement and the information that must persist between them.

The resulting solution consists of a \texttt{run(ctx)} entry point, its perception and operation helpers, any required data, and the execution configuration. The first development runs establish whether these components load correctly and can carry out the intended stages. The agent then uses their observations and failures to refine the solution. Initial construction and later improvement use the same execution interface; later iterations start from a retained solution with an existing record of its behavior.

\subsection{Episode Execution and Evidence Collection}
\label{app:rsi_episode_execution}

The agent invokes the supplied \texttt{eval.sh} entry point to evaluate a selected task configuration and seed, connecting the policy adapter to the RoboDojo simulator. Each episode creates a fresh execution context and starts the task program. The entry point is a Python generator. Computation helpers return estimates or plans without advancing control. Motion helpers update the joint and gripper targets in the context and yield control steps; they can also return a local outcome to the calling routine. At each ordinary yield, the runtime sends the pending command to the simulator, updates the context with the next observation, and resumes the program. Local variables and episode memory retain the current stage, previously observed objects, completed operations, and retry state. This is how EEP capability calls and physical feedback remain connected throughout a multi-step task.

The program determines when a new observation changes the next operation. A grasp routine, for example, can close the gripper, lift, inspect the gripper reading, and decide whether to transport the object or try another grasp. After placement, a new image can determine whether the next stage should begin. Recovery can change the approach, select another candidate or arm, or obtain another observation. Task routines can check retry limits and the control steps reserved for subsequent operations before starting another attempt. Figure~\ref{fig:rsi_program_structure} illustrates this organization; the agent can revise the perception, operation, checking, and recovery routines across development rounds.

\begin{figure}[t]
  \centering
  \begin{minipage}{0.96\linewidth}
  \small
\begin{verbatim}
def run(ctx):
    state = initialize_from_observations(ctx)
    while has_unfinished_work(state):
        if not enough_steps_for_attempt(ctx, state):
            break
        target = estimate_target(ctx, state)
        plan = choose_operation(ctx, target, state)
        if plan is None:
            break
        yield from execute_operation(ctx, plan)
        outcome = check_progress(ctx, state)
        ctx.log("stage", outcome=outcome.label)
        if outcome.confirmed:
            update_progress(state, outcome)
        elif recovery_available(ctx, state):
            yield from recover(ctx, state)
        else:
            break
    if has_unfinished_work(state) and handoff_available(ctx):
        yield request_policy_handoff(ctx)
\end{verbatim}
  \end{minipage}
  \caption{Illustrative task-program structure. Helper names are schematic. Motion routines yield control steps; progress checks use updated observations. Recovery availability includes retry and remaining-step conditions. Terminal perception or planning failures require explicit task-local handling. The agent revises these routines between development runs.}
  \label{fig:rsi_program_structure}
\end{figure}

An action policy provides an additional execution capability. When the program exhausts its available plan or recovery, it can request that the policy continue from the current physical state. In this implementation, this request occurs at a task-declared checkpoint before abandonment cleanup, and the policy receives current RGB images, robot state, and the task instruction. It then controls that environment until the episode ends; reset starts a new program instance. A program without an available code plan can request policy execution at its first control step. Both the operations preceding the handoff and the condition triggering it are editable parts of the task solution. Their effect is assessed using the outcome of the complete episode.

Execution produces two complementary forms of evidence. Program records, written through \texttt{ctx.log} and \texttt{ctx.snap}, expose stage events, estimates, local checks, retries, and selected images; adapter records additionally describe policy handoffs and execution errors. RoboDojo's evaluator produces the episode's success flag and score. The agent associates these records with the executed version and episode, so that it can relate a task failure to the decisions that preceded it. Local checks support online control, while the evaluator supplies the task outcome used during development. Success flags, scores, layout identifiers, and seeds are not inputs to the deployed task program.

\subsection{From Failure Diagnosis to Program Revision}
\label{app:rsi_candidate_construction}

An improvement round starts from the retained program and its evaluation records. The agent first checks that the requested episodes completed and that the results belong to the intended version. It then groups failures by the stage and mechanism visible in the records, counts each group, and selects representative episodes. This prevents a failure at initial recognition, a lost grasp, an exhausted plan, and an interrupted evaluation from being treated as the same problem. The output is a specific failure mode to investigate, supported by episode records.

For each selected failure mode, the agent identifies the earliest observable divergence from the intended procedure and connects it to a modifiable decision. In \texttt{cover\_blocks}, failed episodes stopped during initial recognition, before cup manipulation. The red-target mask included a large tabletop region. This evidence pointed to the segmentation rule: if background color caused the recognition failure, changing how the target was distinguished from the nearby table should recover valid block regions and allow manipulation to begin. The hypothesis therefore specified an observed failure, a suspected mechanism, an editable routine, and a predicted change in behavior.

When the records leave competing explanations unresolved, the agent tests them before committing to a repair. It constructs isolated comparison variants from the same base, changing only the mechanism under examination where feasible. Variants run on matched scene layouts, and the agent checks whether the predicted intermediate behavior changes and whether that change improves the complete task outcome. A hypothesis contradicted by the comparison is recorded and returns the process to diagnosis. This step prevents a plausible explanation from becoming a program change without an examination of its effect.

Once the evidence supports a direction, the agent implements a candidate in an isolated working version. Changes can affect target estimation, observation timing, grasp or placement planning, operation order, dual-arm coordination, progress checks, recovery, or policy handoff. For the recognition example, the candidate replaces absolute-hue segmentation with comparison against adjacent tabletop regions. Its predicted effect is concrete: the tabletop should cease to dominate the target mask, the three block locations should be recovered, and the remaining task stages should execute. A candidate record retains the parent version, supporting episodes, hypothesis, changed routines, expected behavior, and potentially affected tasks.

When a revision introduces or changes object geometry or another measured quantity, the agent must also establish how that value is obtained. It identifies the operation consuming the value and the error that operation can tolerate, then designs a measurement from robot images or state. The associated evidence folder contains recorded inputs, derivation scripts, and a check comparing the stored and recomputed values within that tolerance. Robot calibration, measured object properties, and retry or reserve settings have different sources and are documented accordingly. This measurement procedure supports program construction and revision; agreement with a stored value alone does not establish improved task execution.

\subsection{Validation, Retention, and the Next Iteration}
\label{app:rsi_validation}

The agent first runs inexpensive checks on the candidate: imports, task resolution, unit tests, and resource references. Independent review checks the implementation and, where applicable, recomputes measurements from the recorded inputs. The evaluated version is then fixed, including the task program, shared helpers, data, and policy and inference configuration. A later edit creates a different candidate, so its results cannot be attributed to the earlier version. These checks make a candidate ready for execution; the next step tests whether its proposed behavioral change works.

The parent and candidate are evaluated with the same task conditions and execution budgets. Comparisons pair episodes by the initial layouts actually executed. This matters because a simulator failure can cause an episode to be replaced, so a shared seed alone does not guarantee matching scenes. Unmatched episodes are reported separately. For contact-rich tasks with substantial run-to-run variation, the comparison requires repeated executions of each version on each layout. The agent checks whether the intended behavior occurred, compares native success and score, and examines both newly successful episodes and previous successes that became failures. Changes to shared helpers also require evaluation of affected tasks.

Acceptance follows the rule established before the candidate results are observed. The resolution of a comparison is estimated from the standard error of paired repeated-run differences at the chosen confidence level. A threshold of baseline minus resolution is used to screen for detectable regression. Passing that threshold supports only the statement that a regression was not detected at this resolution. A claim of improvement additionally requires a positive change distinguishable from that variation. A candidate with incomplete evidence returns for further evaluation; a contradicted hypothesis or an unsupported revision is recorded, and the retained solution continues to be used. Independent review and final human acceptance govern integration of a supported candidate.

Each completed round leaves two outputs. The retained execution version determines how the next episodes estimate targets, choose operations, check progress, and recover. The development record preserves the observed failure modes, tested explanations, candidate changes, comparisons, and acceptance decision. Rejected hypotheses remain useful because they narrow subsequent diagnosis; useful observations can be retained even when the candidate is rejected. A new episode initializes its own task context, while the next development round reads the retained version and accumulated records. This inheritance connects repeated execution to recursive improvement of the task solution.

Development trials guide diagnosis and candidate selection. Final acceptance requires evaluating the assembled configuration over the benchmark's task configurations, seeds, and native episode counts. The development layouts overlap scored layouts, so development success is not an independent estimate of held-out performance. Results must be associated with their evaluated version and coverage. The main text reports overall system performance; the following historical task comparisons illustrate how particular revisions were developed and checked.

\subsection{Task-Level Examples of Self-Improvement}
\label{app:rsi_results}

The following cases connect execution evidence, an agent-proposed program change, and complete task reevaluation. Table~\ref{tab:rsi_version_results} reports the existing task-version comparisons under their respective evaluation conditions. These cases illustrate different points in the development loop: repairing an upstream perception failure, expanding feasible grasp plans, and returning a solution to development after broader reevaluation.

\begin{table}[htbp]
    \centering
    \caption{Historical task-version comparisons. Cover-blocks versions each run 50 episodes for each of seeds 0, 1, and 2. Tower-building versions each run layouts 0--49 of seed 0 once. Parentheses give successful and total episodes.}
    \label{tab:rsi_version_results}
    \small
    \setlength{\tabcolsep}{4pt}
    \renewcommand{\arraystretch}{1.15}
    \begin{tabular}{@{}p{0.18\linewidth}p{0.36\linewidth}p{0.19\linewidth}p{0.19\linewidth}@{}}
        \toprule
        Task & Main revision & Before SR (\%) & After SR (\%) \\
        \midrule
        Cover blocks & Use local color comparison against neighboring tabletop regions & 32.0 (48/150) & 100.0 (150/150) \\
        Build tower & Revise object geometry, gripper-clearance checks, and grasp search & 96.0 (48/50) & 100.0 (50/50) \\
        \bottomrule
    \end{tabular}
\end{table}

\subsubsection{Cover Blocks: Repairing Recognition Before Manipulation}

The earlier program recognized blocks with fixed absolute-hue intervals. In its first three-seed evaluation, 102 of 150 episodes stopped during initial perception. The erroneous red mask contained approximately 69,000--76,000 pixels, whereas a real block occupied approximately 192--262 pixels. Examining these records localized the failure to recognition before any cup grasping or transport.

The agent replaced the absolute-hue rule with the local color comparison described above. The revised recognition supplied the color--position correspondence needed by the subsequent covering and uncovering stages.

The candidate succeeded on the same 40 development layouts on each of two machines, then completed all 150 episodes in the three-seed reevaluation. The historical success rate rose from 32.0\% to 100.0\%. Along with the recognition change, the development procedure retained a cross-machine replay requirement for color-dependent programs before version freezing. The case illustrates inheritance of both an executable method and a lesson about how to validate it.

\subsubsection{Build Tower: Revising Geometry and Grasp Search}

The tower-building task requires eight blocks arranged as a two-level structure with a flat plate and triangular roof. The earlier version completed 48 of 50 seed-0 layouts. The two failures ended when no collision-free grasp was found, once for a pillar and once for the flat plate. These termination records directed the agent toward grasp feasibility in crowded arrangements.

Analysis identified two limitations. Approximating the triangular-prism roof as a cuboid rejected feasible grasps near the adjacent plate, while clearance checks omitted interference between the gripper's wider upper body and an already placed long plank. The candidate used triangular-prism geometry for the roof, included the gripper body in the clearance model, and searched over grasping face, height, offset, and opening width.

On the same 400 synthetic layouts, offline search reduced layouts without a found grasp from 11 to 0. Complete-task reevaluation then preserved the previous 48 successes and completed the two previously failed layouts, yielding 50/50 successes. The offline result checked the intended planning change; the task rerun checked its effect across the full sequence. The comparison characterizes the revision on these matched layouts.

\subsubsection{Stacking Toy: Using Broader Reevaluation to Reopen Development}

The stacking-toy task requires sorting and inserting ten parts in sequence. One frozen version reached 90.0\% success on its development batch but 70.0\% across 150 reevaluation episodes from three seeds. These are different layout sets for the same program version. The broader result was retained, and the task returned to development. This case shows how validation can identify unresolved difficulty even when the development batch appears successful.

The task records and comparisons are documented in the \href{https://agirobot.feishu.cn/docx/RZT2dJKRxo7qiNxHKIIcyFzsnt0#doxcnOJK7JRg06RO0cojcaJk09u}{cover-blocks}, \href{https://agirobot.feishu.cn/docx/RZT2dJKRxo7qiNxHKIIcyFzsnt0#doxcnwfaix2yXsFvmPbMBiGMOFb}{tower-building}, and \href{https://agirobot.feishu.cn/docx/RZT2dJKRxo7qiNxHKIIcyFzsnt0#doxcn0wGROE9xVBc5UuEpmaZTPc}{stacking-toy} entries of \emph{Code as Policy: All 42 RoboDojo Tasks}.

\clearpage

\section{Detailed Experimental Setup}
\label{app:detailed_exp_setup}

The task descriptions below specify goals and constituent operations, including coordination and resumption of unfinished work. SR, TC, and the common failure-termination rules follow Section~\ref{sec:overall_performance}.

Table~\ref{tab:task_configuration_pending} summarizes embodiments and guidance. Navigation and manipulation in the overall store comparison are policy-driven for all four methods.

The per-task results in Table~\ref{tab:gm_overall} are averaged across groups of trials with randomized layouts; each configuration in Table~\ref{tab:capability_expansion} is evaluated on 100 trials with randomized layouts.

\begin{table}[htbp]
  \centering
  \caption{Real-world tasks, embodiments, and policy guidance available to Genie Master-Harness and Human Orchestration. Policy variants for the overall comparison use the same base model, demonstration data, and training settings. Entries list subtask instructions and task-specific visual options, selected per invocation. The guidance interface additionally supports optional fine-grained language (DensePrompt; Section~\ref{sec:in_context_guidance}).}
  \label{tab:task_configuration_pending}
  \small
  \setlength{\tabcolsep}{4pt}
  \renewcommand{\arraystretch}{1.15}
  \begin{tabular}{@{}p{0.28\linewidth}p{0.25\linewidth}p{0.41\linewidth}@{}}
    \toprule
    Task & Embodiment & Available policy guidance \\
    \midrule
    Hosting guests & One G2, two G1 & Subtask \\
    Tablecloth spreading & Two ARX AC ONE & Subtask \\
    Office-supply search & One G2 & Subtask; spatial cues \\
    Item retrieval & G2 and ARX AC ONE & Subtask; spatial cues, object references\\
    Restocking & G2 and ARX AC ONE & Subtask; spatial cues, object references \\
    Cleaning & One ARX AC ONE & Subtask; spatial cues \\
    \bottomrule
  \end{tabular}
\end{table}

\begin{figure}[htbp]
    \centering
    \includegraphics[width=\linewidth]{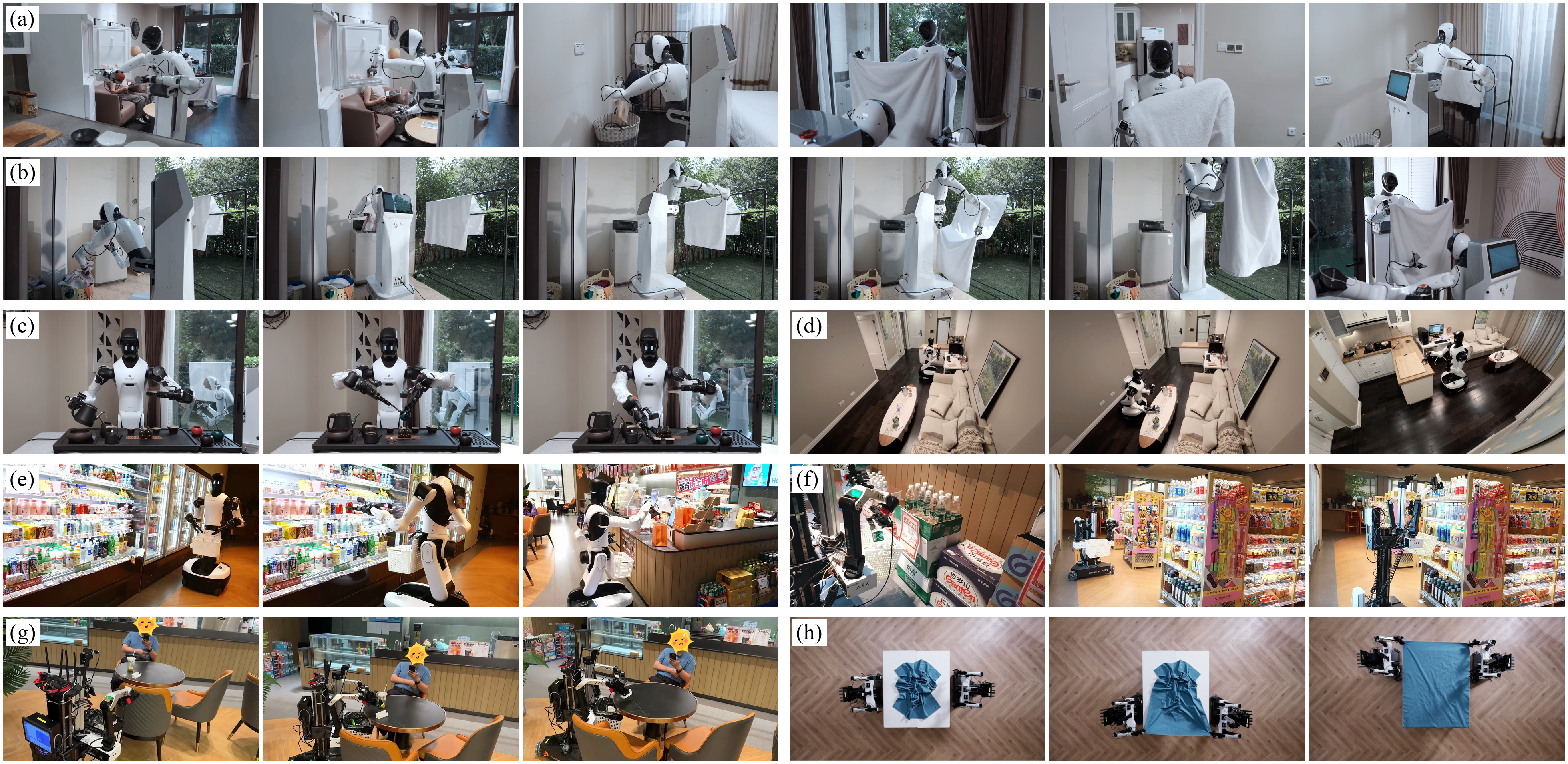}
    \caption{\textbf{Representative real-world task executions.} (a)--(c) Activities within hosting guests: (a) household preparation and towel handling, (b) laundry and collaborative towel retrieval, and (c) tea preparation. (d) Office-supply search. (e) Convenience-store item retrieval. (f) Restocking. (g) Cleaning. (h) Two-robot tablecloth spreading. Images within each panel are arranged from left to right.}
    \label{fig:task_steps}
\end{figure}

Figure~\ref{fig:task_steps} illustrates the task procedures described below.

\paragraph{Capability invocation and task continuity.}
Embodiment implementations manage robot instances, bindings, calibration, and connections to execution services.
EEP's Capability contract separates the requested operation from its robot-specific execution. For item retrieval, the domain supplies the target and destination; the embodiment connects navigation and manipulation capabilities to the selected robot. The agent supplies selected policy conditions through the Guidance contract, such as the catalog reference described below. 
The agent interprets status and physical evidence under the Feedback contract, updating retained progress under Continuity or revising the next invocation after a recoverable error. This describes the interface semantics rather than a particular logged call.

The hosting-guests procedure illustrates how these interfaces compose across robots: ongoing household activities establish assignments and progress; the towel request introduces shared work; the original unfinished activities remain in task context; and completion feedback supports returning to that work. Retaining progress identifies what remains to be done, while current observations inform the next execution. Tablecloth spreading additionally requires coordinated physical motion; its end-to-end result evaluates the integrated robot system, rather than isolating task-level orchestration.

\subsection{Home Setting}

\paragraph{Hosting guests.}
\label{app:hosting_guests}
One AGIBOT G2 and two AGIBOT G1 robots collaboratively prepare ingredients, tidy rooms, do laundry, and make tea. Figure~\ref{fig:task_steps}(a)--(c) illustrates these household activities, including refrigerator interaction, laundry handling, and tea preparation. During execution, an additional request to retrieve a bath towel from the balcony is introduced at a randomly selected time. Two robots must suspend their current activities, jointly retrieve the towel, and subsequently resume their unfinished work. The towel-handling frames in panels~(a) and~(b) illustrate the shared manipulation required by this interruption. The task evaluates allocation of concurrent work, coordination for a higher-priority request, and preservation of task progress across interruption and resumption.

\paragraph{Office-supply search.}

A single AGIBOT G2 inspects an office desk, identifies missing supplies, searches the surrounding room, and returns the missing items to the desk. Figure~\ref{fig:task_steps}(d) shows the robot operating at the desk and searching other locations in the home. Candidate search locations include a coffee table, a bar counter, a bed, and cabinets; the missing items and their locations are varied across trials. Because target locations are not supplied in advance, the robot must update its search using current observations and retain which items have already been found and returned. This task combines scene inspection, object identification, navigation, and manipulation with task-state maintenance.

\subsection{Convenience-Store Setting}

Experiments are conducted in a real convenience store with more than 1,000 products, using one ARX AC ONE and one AGIBOT G2 across item retrieval, restocking, and cleaning. Figure~\ref{fig:task_steps}(e)--(g) illustrates these tasks in the shelf and seating areas. Each product is registered in the store catalog with an object reference image and shelf location. For a requested product, the agent retrieves its reference image as policy guidance and its location as task context.

\paragraph{Item retrieval.}
Given a customer order, the robot locates the requested product, distinguishes it from nearby merchandise, and retrieves it from the shelf. Figure~\ref{fig:task_steps}(e) illustrates shelf approach, target acquisition, and retrieval. The large assortment requires fine-grained identification of the requested product and accurate grasping among neighboring items.
\paragraph{Restocking.}
The robot transports products to their designated shelf locations and places them among existing merchandise. Figure~\ref{fig:task_steps}(f) illustrates product handling, transport, and shelf placement. The task requires matching each product to its destination and executing placement in a cluttered display.
\paragraph{Cleaning.}
The robot identifies and removes trash from the store. Figure~\ref{fig:task_steps}(g) shows an ARX AC ONE approaching the seating area and collecting discarded items from a table. The task requires distinguishing trash from merchandise and other objects that should remain in place, followed by physical removal of the selected items.

\subsection{Office Setting}

\paragraph{Tablecloth spreading.}
Two ARX AC ONE robots jointly unfold a tablecloth and spread it over a table. Figure~\ref{fig:task_steps}(h) shows the progression from a crumpled cloth to coordinated spreading and final placement. Since both robots manipulate the same deformable object, the timing and progress of their actions must be aligned; premature or delayed motion by either robot can wrinkle or displace the cloth. The task evaluates coordination during shared manipulation and placement.

\clearpage

\section{Guidance and Policy Training}
\label{app:guidance_training}

This appendix details how demonstration annotations and policy training make EEP's Guidance contract usable during execution (Section~\ref{sec:in_context_guidance}). The contract specifies available conditions; training teaches the policy to interpret them alongside current observations.

\paragraph{Temporal alignment of spatial guidance.}
Spatial cues are normalized by image width and height and rendered on a head-camera reference frame. Let $t_0$ denote the start of the current subtask. For a training example at demonstration-frame index $t$, we sample a reference index $\tau$ and construct its annotated image as
\begin{equation}
    \tau\sim q_t,\qquad
    \operatorname{supp}(q_t)\subseteq\{t_0,\ldots,t\},\qquad
    c_\tau=\mathcal{R}(I_\tau,z_\tau),
    \label{eq:spatial_condition_sampling}
\end{equation}
where $I_\tau$ is the reference image, $z_\tau$ contains its box or point labels, and $\mathcal{R}$ renders those cues. Tracking extends sampled-keyframe annotations to per-frame labels, allowing reference sampling throughout this interval. The policy input uses $g_t=c_\tau$ with current observations and action supervision at $t$.

At inference, let guidance update $\tilde g_j$ become available at observation-frame index $b_j$. The condition in Eq.~\ref{eq:guidance_conditioned_execution} is
\begin{equation}
    g_t=\tilde g_{j(t)},\qquad j(t)=\max\{j:b_j\leq t\}.
    \label{eq:guidance_update_timing}
\end{equation}
Set $b_0$ to subtask start with possibly empty $\tilde g_0$. For spatial guidance, $\tilde g_j=c_{\tau_j}$ with $\tau_j\leq b_j$. The offset $b_j-\tau_j$ includes the interval between reference capture and guidance availability, including agent processing; $t-b_j$ measures subsequent reuse. Temporal-offset augmentation varies reference age $t-\tau$ while keeping current observations and action targets aligned. This prepares the policy to use delayed guidance that remains fixed as execution proceeds. This alignment addresses the age of guidance inputs, complementing reasoning reuse and asynchronous action chunking, which address the scheduling of deliberation and action generation \citep{ling2026gtavla,black2025rtc}.

\paragraph{Temporal-offset ablation.}
The ablation fixes the spatial reference to the first frame of each subtask ($\tau=t_0$) throughout training, instead of sampling it from the subtask prefix. Both policies use the same demonstration data and otherwise identical training settings. The fixed-reference condition reduces convenience-store item-retrieval success by 9 percentage points. This comparison tests the benefit of varying the reference frame during training.

\paragraph{Training configuration.}

\begin{figure}[htbp]
    \centering
    \includegraphics[width=\linewidth]{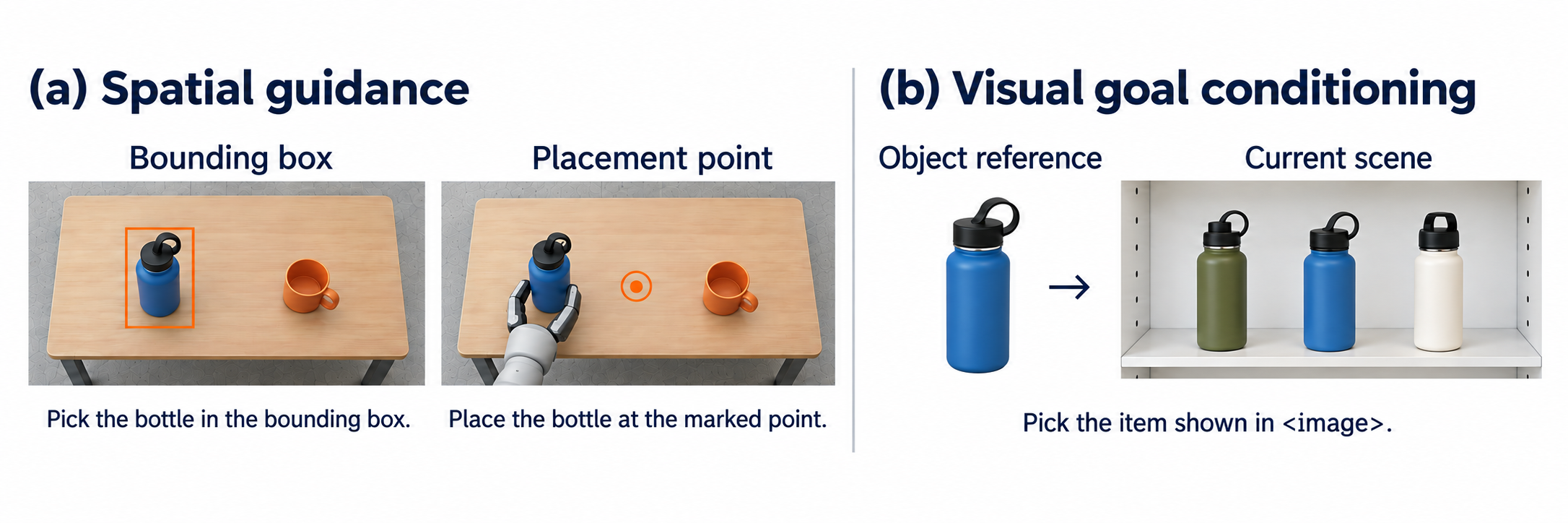}
    \caption{Examples of agent-provided guidance. \textbf{(a)} Spatial cues identify the object to pick with a bounding box and the placement location with a point. These cues are rendered on reference observations; the policy also receives current observations (Eqs.~\ref{eq:guidance_conditioned_execution} and~\ref{eq:spatial_condition_sampling}). \textbf{(b)} An object reference image specifies target appearance; the shelf view illustrates its correspondence to an object in the scene. Panels (a) and (b) illustrate alternative visual conditions. Images are schematic illustrations.}
    \label{fig:guidance_modalities}
\end{figure}

Unless otherwise specified, we follow the standard $\pi_{0.5}$ fine-tuning recipe \citep{pi2025pi05}, with the guidance inputs and annotations described above. All policies trained for our experiments use demonstration datasets of equal total duration. Policies are co-trained across tasks using 16 NVIDIA H100 GPUs and an action horizon of 30. When visual guidance is used, the selected annotated observation or object reference occupies one additional image input alongside the usual camera views. \textsc{Genie Master-Harness} supplies subtask instructions in every task; Table~\ref{tab:task_configuration_pending} lists task-specific visual guidance options. Figure~\ref{fig:guidance_modalities} illustrates the visual conditions; Table~\ref{tab:guidance_training} summarizes all three guidance forms.
Training object references are drawn from the registered product catalog. We use generative reference-image augmentation to produce stylistically varied cards of the same product, with the aim of reducing dependence on a single visual presentation while preserving product identity.

\begin{table}[!ht]
  \centering
  \caption{Guidance across policy training and agent-driven execution.}
  \label{tab:guidance_training}
  \small
  \setlength{\tabcolsep}{5pt}
  \renewcommand{\arraystretch}{1.15}
  \begin{tabular}{@{}p{0.18\linewidth}p{0.37\linewidth}p{0.39\linewidth}@{}}
    \toprule
    \raggedright Guidance & \raggedright Training & \raggedright Inference \tabularnewline
    \midrule
    \raggedright Spatial guidance & \raggedright Tracking extends keyframe boxes and points to per-frame labels. An annotated reference sampled from the subtask prefix is paired with current observations and actions. & \raggedright Agent-drawn bounding boxes and points on a previously captured frame, retained as a fixed visual condition alongside current observations. \tabularnewline
    \addlinespace

    \raggedright Visual goal conditioning & \raggedright Object reference images paired with observations and demonstrated actions for the corresponding target. & \raggedright Agent-supplied target reference provided as an additional image alongside current camera views. \tabularnewline
    \addlinespace

    \raggedright DensePrompt & \raggedright Structured annotations derived from demonstration videos, actions, and instructions are rendered as detailed language and paired with the demonstrated actions. & \raggedright Optional detailed language guidance supplied by the agent. These descriptions specify execution details such as approach direction or grasp angle. \tabularnewline
    \bottomrule
  \end{tabular}
\end{table}

The capability-expansion study varies guidance inputs, available tools, and head/waist control allocation around a shared C3--C5 checkpoint (Section~\ref{sec:capability_expansion}). The product-generalization study instead compares separately trained text-only and EEP-guided policies, with the latter conditioned on object reference images (Section~\ref{sec:unseen_product_generalization}). 
Mean recorded retrieval times over successful trials for C1--C5 are 2,143, 681, 32, 16, and 14 seconds, respectively. Failed trials are excluded; trials that succeed after retries are included. These means are conditioned on success and summarize different successful-trial subsets, so we do not use their ratios to quantify speedup.

\begin{table}[!ht]
  \centering
  \caption{Policy-training overview. The overall comparison matches the base model, demonstration data, and training settings across policy variants; each product-generalization pair matches demonstrations, steps, and batch size.}
  \label{tab:training_details_pending}
  \small
  \setlength{\tabcolsep}{4pt}
  \renewcommand{\arraystretch}{1.15}
  \begin{tabular}{@{}p{0.30\linewidth}p{0.64\linewidth}@{}}
    \toprule
    Setting & Configuration \\
    \midrule
    Initialization & $\pi_{0.5}$ fine-tuning by default \\
    Demonstration budget & Equal total duration across trained policies \\
    Overall comparison & Separately trained policy variants; same base model and demonstrations, with matched training steps, learning rates, and other training settings \\
    Training resources & 16 NVIDIA H100 GPUs; cross-task co-training \\
    Action horizon & 30 predicted actions \\
    Visual guidance input & Additional images when visual guidance is used \\
    Training object references & Catalog images with generative style augmentation \\
    Capability expansion & Shared checkpoint for C3--C5 \\
    Product generalization & Separate text-only and EEP-guided policies at each SKU scale, using object-reference guidance for the latter; matched demonstrations, steps, and batch size \\
    \bottomrule
  \end{tabular}
\end{table}
\clearpage
\section{Supplementary Deployment Details}
\label{app:deployment_records_pending}
Table~\ref{tab:store_task_arrivals} summarizes task-trigger mechanisms during the 24-hour store deployment window (Section~\ref{sec:persistent_deployment_mj}). Through EEP, the agent assigns capable, available robots and invokes workflows, using physical feedback and retained task state to determine subsequent steps. This case illustrates ongoing orchestration; it does not measure throughput or establish uninterrupted autonomy.
\begin{table}[htbp]
  \centering
  \caption{Task generation and continuation in the convenience-store deployment. The table summarizes trigger mechanisms and their role in ongoing orchestration.}
  \label{tab:store_task_arrivals}
  \small
  \setlength{\tabcolsep}{4pt}
  \renewcommand{\arraystretch}{1.15}
  \begin{tabular}{@{}p{0.18\linewidth}p{0.36\linewidth}p{0.40\linewidth}@{}}
    \toprule
    Task source & Representative trigger & Role in ongoing work \\
    \midrule
    \raggedright Schedule & \raggedright Periodic shelf inspection & \raggedright Initiates routine work without a new customer request. \tabularnewline
    \addlinespace
    \raggedright Execution outcome & \raggedright A detected shelf shortage triggers product-specific restocking & \raggedright Connects an observed physical condition to a follow-up task. \tabularnewline
    \addlinespace
    \raggedright External request & \raggedright On-site app orders or delivery-platform orders & \raggedright Introduces retrieval work for assignment to an available, capable robot. \tabularnewline
    \bottomrule
  \end{tabular}
\end{table}

\FloatBarrier
\section{Reflection and Memory Consolidation}
\label{app:reflection_evidence_pending}
We illustrate the third round of office-supply search (Section~\ref{sec:memory_orchestration}) using translated, condensed memory excerpts formatted as prompt context.
Temporary memory records individual tasks, outcomes, and corrective notes; long-term memory retains reusable instructions across rounds. These records illustrate how experience informs later capability selection and feedback assessment within EEP; they are distinct from the retained task state used to continue unfinished work. Colors connect selected temporary-memory passages to the corresponding long-term rules. \texttt{NEW} and \texttt{REFINED} identify changes relative to the previous round; \texttt{RETAINED} identifies an existing rule reinforced by another event.

\noindent\textbf{Color key:}
\textcolor{memoryWorkspace}{workspace and posture};
\textcolor{memoryIdentity}{object identity};
\textcolor{memoryGrasp}{grasp retention};
\textcolor{memoryRecovery}{service recovery}.

\begin{memoryprompt}{Long-term memory before round 3 | selected entries}
Complete each item in order: locate, pick, return, place.
Count an item as complete only after placement.

\medskip
Confirm the target exists and its appearance matches. If recognition is missing or the location is inconsistent, change viewpoint and check again.

\medskip
Keep the occupied gripper closed during arm retraction, posture changes, and travel; release only at placement. A dropped item is a failure.

\medskip
Track the occupied hand, held object, and delivery point. Treat old locations as search clues; update missing items and searched places after each observation.
\end{memoryprompt}

\begin{memoryprompt}{Temporary memory during round 3 | four selected task records}
\textbf{[T1 | 14:22--14:48 | SUCCESS]}

Start/end: office desk. Retrieved the notebook from the coffee table and the earphone case from the bedroom cabinet; both placements were confirmed.

\textcolor{memoryWorkspace}{Note: A person's hand entered the workspace during the earphone pick. Paused immediately; resumed after observing that the hand had left and rechecking the target position. Used the standard posture before navigation and the location-specific working posture after arrival.}

\medskip\hrule\medskip
\textbf{[T2 | 14:51--15:04; correction 15:08 | FAILURE]}

Initial record: success. Returned the bottle from the foot of the bed; assumed the earphone case was already on the desk.

\textcolor{memoryIdentity}{Correction: A different object at the desk edge was mistaken for the earphone case. The real case remained at the bar counter, so the task was incomplete. Confirm the case's silver-white, round appearance at close range; edge-of-image, occluded, or unclear objects must not be accepted as the target.}

\medskip\hrule\medskip
\textbf{[T6 | 15:56--16:10 | FAILURE]}

Returned the tissues from the coffee table. At the bedroom cabinet, the right hand grasped the earphone case but opened after arm retraction, dropping it before delivery.

\textcolor{memoryGrasp}{Note: Keep the gripper closed throughout retraction and transport; release only when placing the item on the desk. This drop makes the task a failure.}

\medskip\hrule\medskip
\textbf{[T7 | 16:16--16:46 | SUCCESS]}

Retrieved the notebook from the bar counter and tissues from the bedroom cabinet; both were returned and placed.

\textcolor{memoryRecovery}{Note: The action service was initially unavailable. Continued after user confirmation and service recovery. The physical-robot backend did not support manual result submission.}
\end{memoryprompt}

\begin{memoryprompt}{Long-term memory after round 3 | retained and updated instructions}
Complete each item in order: locate, pick, return, place. Count completion only after placement. Confirm target presence and appearance before picking.

\medskip
\textcolor{memoryIdentity}{[REFINED | T2] If the target is at the image edge, occluded, or unclear, change viewpoint and verify at close range.}

\textcolor{memoryIdentity}{[NEW | T2] The earphone case must be silver-white and round. Nearby clutter is not a substitute.}

\medskip
\textcolor{memoryWorkspace}{[NEW | T1] Pause immediately when a person or hand enters the workspace. Resume after confirming departure and checking the target position again.}

\textcolor{memoryWorkspace}{[NEW | T1] Use the standard posture before navigation; switch to the working posture only after arrival and navigation stop. Restore the standard posture before leaving.}

\medskip
\textcolor{memoryGrasp}{[RETAINED | T6] Keep the gripper closed during retraction, posture changes, and travel. Release only at placement; a dropped item is a failure.}

\medskip
\textcolor{memoryRecovery}{[NEW | T7] Stop movement on action-service errors; resume when readiness is restored. Failure of manual result submission does not by itself mean the action backend is unavailable.}

\medskip
Other retained instructions: track the occupied hand, held object, and delivery point. Treat old locations as clues; update missing items and searched places after observations. Use a yellow-white soft pack as a tissue cue and a thin brown notebook as a notebook cue. Advance on explicit success-detector confirmation without an additional image check.
\end{memoryprompt}

Consolidation turns T2's object checks, T1/T7's workspace and recovery rules, and T6's handling reminder into instructions for later rounds. These runtime records do not replace the evaluation rules in Section~\ref{sec:overall_performance}, which permit recovery. The excerpts illustrate how execution records are consolidated into instructions for later tasks.

\clearpage
\section{Success Detector Evaluation and Deployment}
\label{app:detector_deployment}
The success/error detector implements the assessment component of EEP's Feedback contract, supplying evidence for progression and recovery. The agent combines this evidence with retained task state under the Continuity contract. Let $\hat y_{k,n}$ be its state prediction at assessment $n$ of invocation $k$. Completion requires two consecutive \texttt{done} predictions within that invocation:
\begin{equation}
    G_{k,n}=\mathbf{1}\!\left[\hat y_{k,n-1}=\texttt{done}\right]
             \mathbf{1}\!\left[\hat y_{k,n}=\texttt{done}\right],
    \quad n\geq 2, \qquad G_{k,1}=0.
    \label{eq:completion_gate}
\end{equation}
$G_{k,n}=1$ authorizes termination and progression; assessment index $n$ need not coincide with policy step $t$. Predictions of \texttt{not\_started} or \texttt{in\_progress} keep the skill active. A recoverable local error prompts revised guidance and another invocation; a failure that invalidates downstream prerequisites or coordination prompts revision of the remaining action list.

This auxiliary study compares seven completion detectors before and after one round of context reflection. The reported on-time rate measures completion-boundary alignment under the two-consecutive-\texttt{done} rule in Eq.~\ref{eq:completion_gate} and a $\pm 1$~s tolerance around the reference boundary. API latency is a separate serving measure; the comparison assesses completion judgments rather than end-to-end online skill switching.

After reflection, the reported on-time rate improves for six models and remains at 100\% for the seventh (Table~\ref{tab:success_detector_reflection}). The mean across models rises from 68.6\% to 94.3\%, illustrating improved completion assessment on the evaluated records through context revision.

\begin{table}[htbp]
  \centering
   \caption{Completion assessment before and after context reflection. On-time rate measures alignment with reference completion boundaries; API latency is reported separately for each serving configuration.}
  \label{tab:success_detector_reflection}
  \footnotesize
  \setlength{\tabcolsep}{2pt}
  \renewcommand{\arraystretch}{1.05}
  \resizebox{0.94\linewidth}{!}{%
    \begin{tabular}{@{}lrrrr@{}}
      \toprule
      Candidate model & \multicolumn{2}{c}{On-time rate (\%) $\uparrow$} & \multicolumn{2}{c}{API latency (s) $\downarrow$} \\
      \cmidrule(lr){2-3}\cmidrule(lr){4-5}
      & Initial & Post-reflection & Initial & Post-reflection \\
      \midrule
      Qwen3.8-27B (local, $4\times$H200, BF16) & 40 & 80 & 1.42 & 1.56 \\
      Qwen3.8-Flash & 60 & 80 & 12.10 & 12.15 \\
      Qwen3.8-Max & 100 & 100 & 25.13 & 25.13 \\
      DeepSeek-V4.1-Flash & 80 & 100 & 4.51 & 4.55 \\
      GPT-5.6 Luna & 60 & 100 & 6.72 & 6.33 \\
      GPT-5.6 Sol & 60 & 100 & 6.98 & 6.85 \\
      GPT-6.0 Astra & 80 & 100 & 7.71 & 7.55 \\
      \bottomrule
    \end{tabular}%
  }
\end{table}

Physical deployment uses a locally served detector; context reflection runs separately from online monitoring.

\FloatBarrier
\section{Detailed LIBERO-Pro Results}
\label{app:libero_pro_details}

Table~\ref{tab:libero_pro_detailed} expands the main-text comparison with per-condition results and the policy baseline for each harness. Harness VLA uses LIBERO-40 + LIBERO-90 fine-tuning, analytic control primitives, and task-specific memory from prior exploration; CaP-X, Pigey, and \textsc{Genie Master-Harness} use LIBERO-40 policies. The \textsc{Genie Master-Harness} checkpoint differs from its listed baseline, so its gain reflects both training and agent-based execution.

\begin{table}[htbp]
  \centering
  \caption{Success rates (\%) and gains over policy baselines on LIBERO-Pro.
  S: position-swap; T: task perturbation. --: not reported.
  Each harness block reports its policy baseline and absolute gain $\Delta$ in percentage points on the same conditions.
  Overall covers eight conditions, except for CaP-X and the Pigey block, which cover six. Literature aggregates retain their reported precision.}
  \label{tab:libero_pro_detailed}
  \scriptsize
  \setlength{\tabcolsep}{2pt}
  \renewcommand{\arraystretch}{1.0}
  \resizebox{\linewidth}{!}{%
    \begin{tabular}{@{}l*{10}{c}@{}}
      \toprule
      Method
      & \multicolumn{2}{c}{Spatial}
      & \multicolumn{2}{c}{Object}
      & \multicolumn{2}{c}{Goal}
      & \multicolumn{2}{c}{LIBERO-10}
      & Overall & $\Delta$ (pp) \\
      \cmidrule(lr){2-3}\cmidrule(lr){4-5}
      \cmidrule(lr){6-7}\cmidrule(lr){8-9}
      & S & T & S & T & S & T & S & T & & \\
      \midrule
      \multicolumn{11}{l}{\textit{Reference methods}} \\
      OpenVLA~\citep{kim2024openvla}
      & 0 & 0 & 0 & 0 & 0 & 0 & 0 & 0 & 0 & -- \\
      $\pi_0$~\citep{black2024pi0}
      & 0 & 0 & 0 & 0 & 0 & 0 & 0 & 0 & 0 & -- \\
      X-VLA~\citep{zheng2025xvla}
      & 0 & 0 & 2 & 8 & 1 & 9 & 0 & 10 & 3.8 & -- \\
      CaP-X (CaP-Agent0)~\citep{fu2026capx}
      & 12 & 14 & 22 & 18 & 26 & 17 & -- & -- & 18.2 & -- \\
      \midrule
      \multicolumn{11}{l}{\textit{Harness VLA: LIBERO-40 + LIBERO-90 fine-tuning}} \\
      $\pi_{\mathrm{RLinf}}$ (policy baseline)~\citep{zhang2026harnessvla}
      & 59 & 42 & 78 & 71 & 42 & 45 & 14 & 49 & 50.0 & -- \\
      Harness VLA (Codex)~\citep{zhang2026harnessvla}
      & 69 & 81 & 91 & 94 & 66 & 75 & 49 & 52 & 72.1 & +22.1 \\
      Harness VLA (CC)~\citep{zhang2026harnessvla}
      & 80 & 94 & 90 & 88 & 87 & 87 & 62 & 71 & \textbf{82.4} & +32.4 \\
      \midrule
      \multicolumn{11}{l}{\textit{Pigey: LIBERO-40 fine-tuning}} \\
      $\pi_{0.5}$ (policy baseline)~\citep{galanti2026pigey}
      & 20 & 1 & 17 & 1 & 38 & 0 & -- & -- & 12.8 & -- \\
      $\pi_{0.5}$ + Pigey~\citep{galanti2026pigey}
      & 66 & 80 & 54 & 54 & 44 & 22 & -- & -- & 53.3 & +40.5 \\
      \midrule
      \multicolumn{11}{l}{\textit{Genie Master-Harness: LIBERO-40 fine-tuning}} \\
      $\pi_{0.5}$ (baseline)
      & 20 & 1 & 17 & 1 & 38 & 0 & 8 & 1 & 10.75 & -- \\
      \textbf{$\pi_{0.5}$ + \textsc{Genie Master-Harness}}
      & 69 & 81 & 93 & 78 & 50 & 40 & 37 & 35 & 60.38 & \textbf{+49.6} \\
      \bottomrule
    \end{tabular}%
  }
\end{table}

\paragraph{Comparison on shared conditions.}
Restricting all three systems to the six Spatial, Object, and Goal conditions gives absolute gains of 23.2 and 31.5 percentage points for Harness VLA (Codex and CC), 40.5 for Pigey, and 55.7 for \textsc{Genie Master-Harness}. These values are computed from the per-condition results before rounding. They describe the reported configurations, whose training coverage, checkpoints, control primitives, and prior exploration differ.

\paragraph{Timing context.}
Harness VLA reports mean planner durations of 344.17~s without reasoning and 529.23~s with high reasoning for Codex~\citep[Table~7 and Appendix~G]{zhang2026harnessvla}. These timings come from a separate LIBERO-Pro evaluation batch and do not measure the CC configuration with the highest success rate in Table~\ref{tab:libero_harness}. They measure episode-level planning time rather than end-to-end execution time.

\FloatBarrier
\clearpage
\section{Convenience-Store Case Records}
\label{app:store_case_records}

Table~\ref{tab:store_case_records} presents cases from a 24-hour real-world convenience-store deployment, grouped by task type. Observation panels show the head and wrist views; result panels show the scene after execution. Instructions are reformatted for presentation; restocking placement circles are retrospective illustrations.

\begingroup
\definecolor{storePickup}{HTML}{EAF5EF}
\definecolor{storeRestock}{HTML}{FBF1E5}
\definecolor{storeCleaning}{HTML}{F2ECF7}
\newcommand{\storegroup}[2]{\colorbox{#1}{\parbox{\dimexpr\linewidth-2\fboxsep\relax}{\strut\textbf{#2}\strut}}\\*[5pt]}
\newcommand{\storeimageheight}{90pt}
\newcommand{\storecase}[3]{%
  \begin{minipage}{\linewidth}
  \begin{tabular}{@{}p{0.33\linewidth}p{0.30\linewidth}p{0.33\linewidth}@{}}
  \centering\textbf{Observation} & \centering\textbf{Guidance} & \centering\arraybackslash\textbf{Result}\\[3pt]
  \centering\includegraphics[width=\linewidth,height=\storeimageheight,keepaspectratio]{figures/store-cases/#1/observation-multiview.png} &
  \centering\includegraphics[width=\linewidth,height=\storeimageheight,keepaspectratio]{figures/store-cases/#1/guidance.png} &
  \centering\arraybackslash\includegraphics[width=\linewidth,height=\storeimageheight,keepaspectratio]{figures/store-cases/#1/result-multiview.png}
  \end{tabular}\par\smallskip
  \textit{EEP-guided instruction:} #3
  \end{minipage}\\[9pt]}
\small
\setlength{\tabcolsep}{3pt}
\setlength{\LTpre}{4pt}
\setlength{\LTpost}{4pt}
\begin{longtable}{@{}p{\linewidth}@{}}
\caption{\textbf{Cases from a 24-hour real-world convenience-store deployment.} Each case pairs its observation and visual guidance with the recorded result. Observation and result panels show the head view above the two wrist views. Group headers report task arrivals during the deployment window; these selected subtasks do not represent the full set of arrivals.}\label{tab:store_case_records}\\
\endfirsthead
\textbf{Table~\thetable\ (continued).} Convenience-store case records.\\[6pt]
\endhead
\endfoot
\endlastfoot
\storegroup{storePickup}{Item retrieval \hfill Task arrivals (24 h): 96}
\storecase{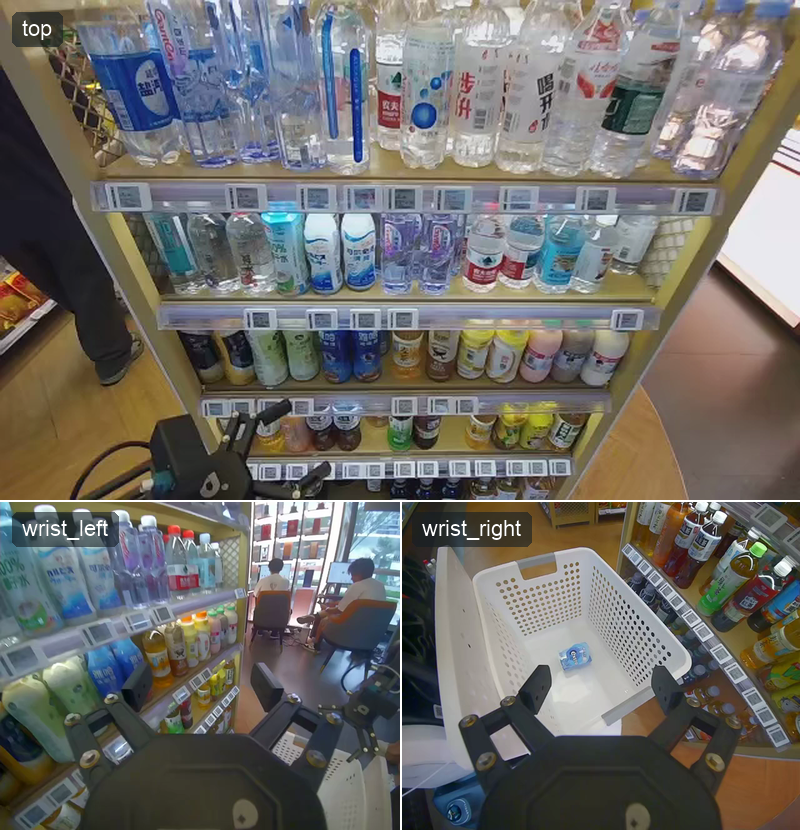}{Task 32136; episode 23265977; L2 1}{Pick the item shown in \texttt{<G1>} from the shelf and place it in the basket.}
\storecase{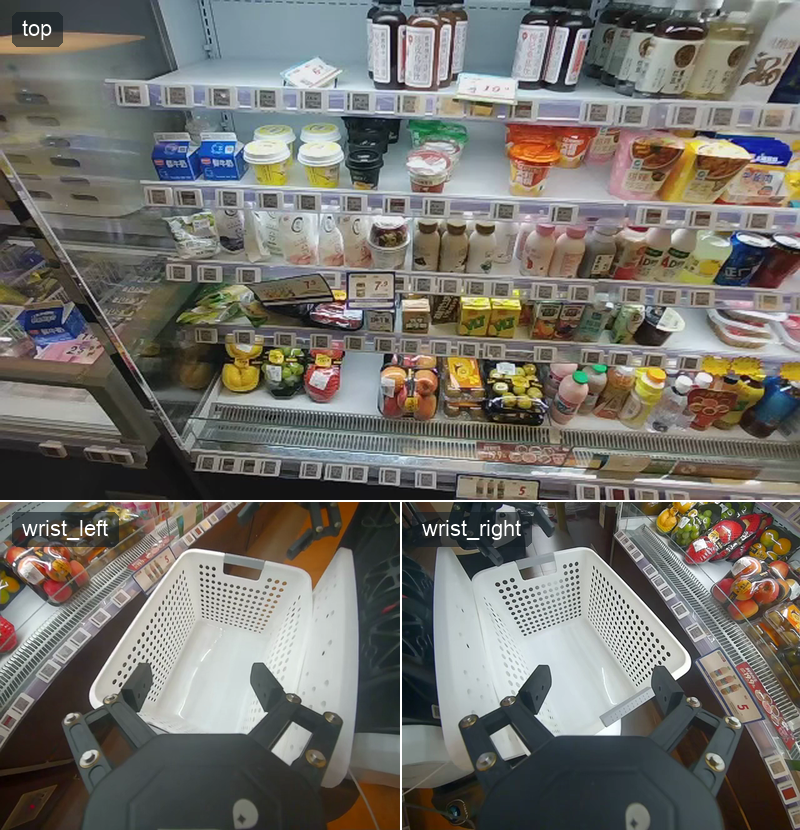}{Task 32136; episode 23432802; L2 1}{Pick the item shown in \texttt{<G1>} from the shelf and place it in the basket.}
\storecase{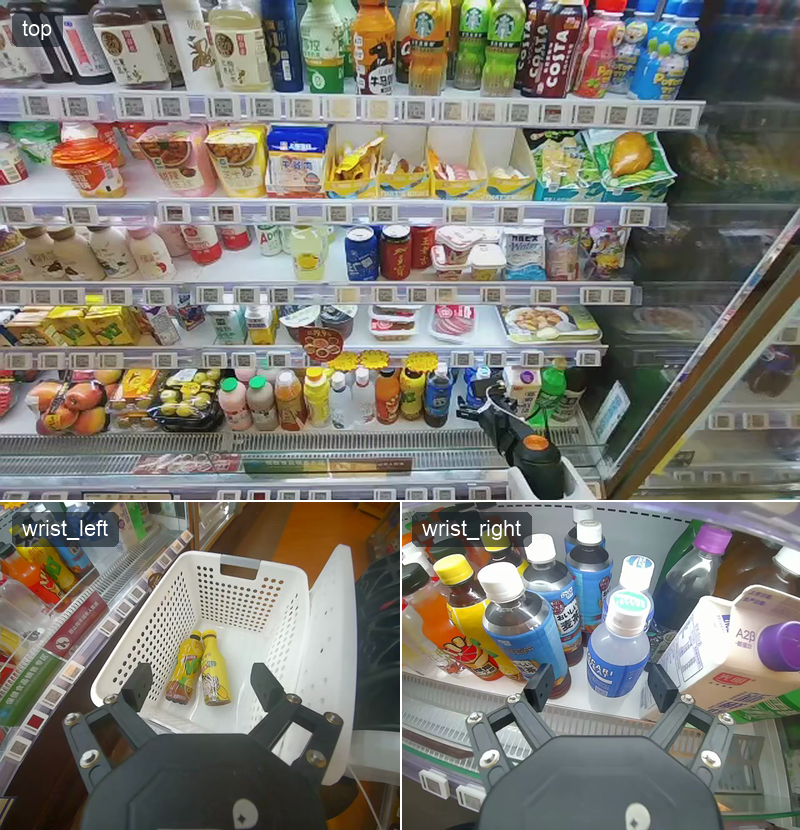}{Task 32136; episode 23438904; L2 1}{Pick the item shown in \texttt{<G1>} from the shelf and place it in the basket.}
\storecase{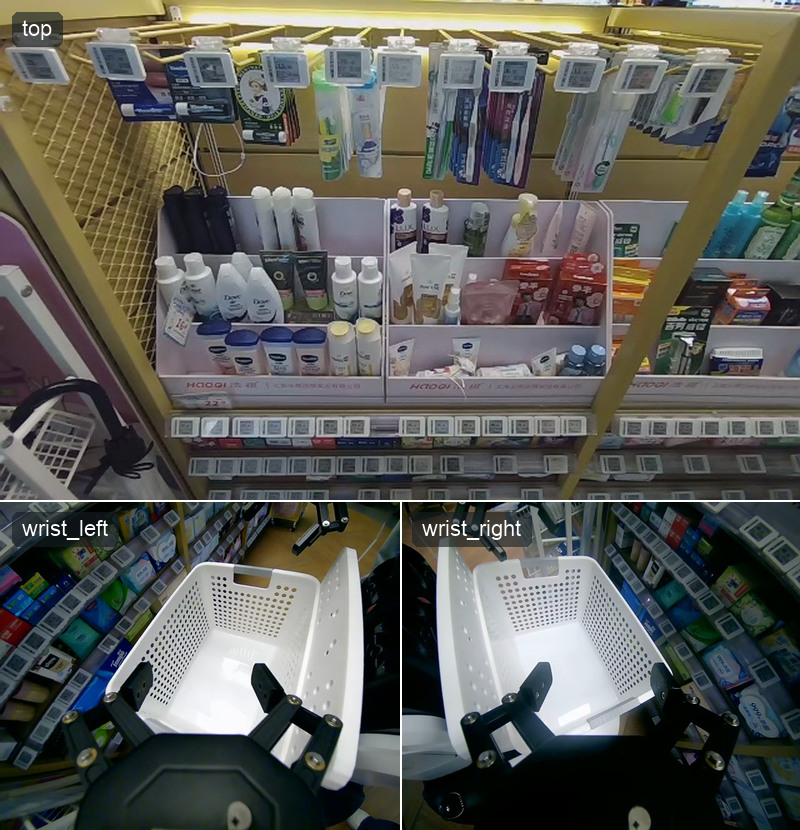}{Task 32136; episode 23427349; L2 1}{Pick the item shown in \texttt{<G1>} from the shelf and place it in the basket.}
\newpage
\renewcommand{\storeimageheight}{100pt}
\storegroup{storeRestock}{Restocking \hfill Task arrivals (24 h): 65}
\storecase{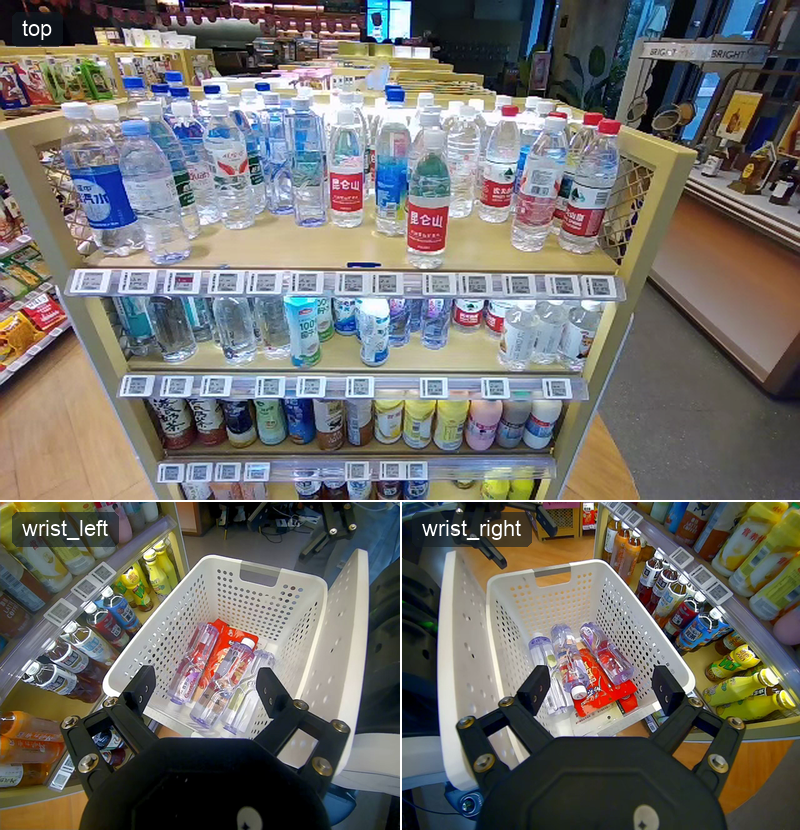}{Task 79555; episode 26401608; L2 1}{Pick the item shown in \texttt{<G1>} from the basket and place it in the circled region in \texttt{<G2>}.}
\storecase{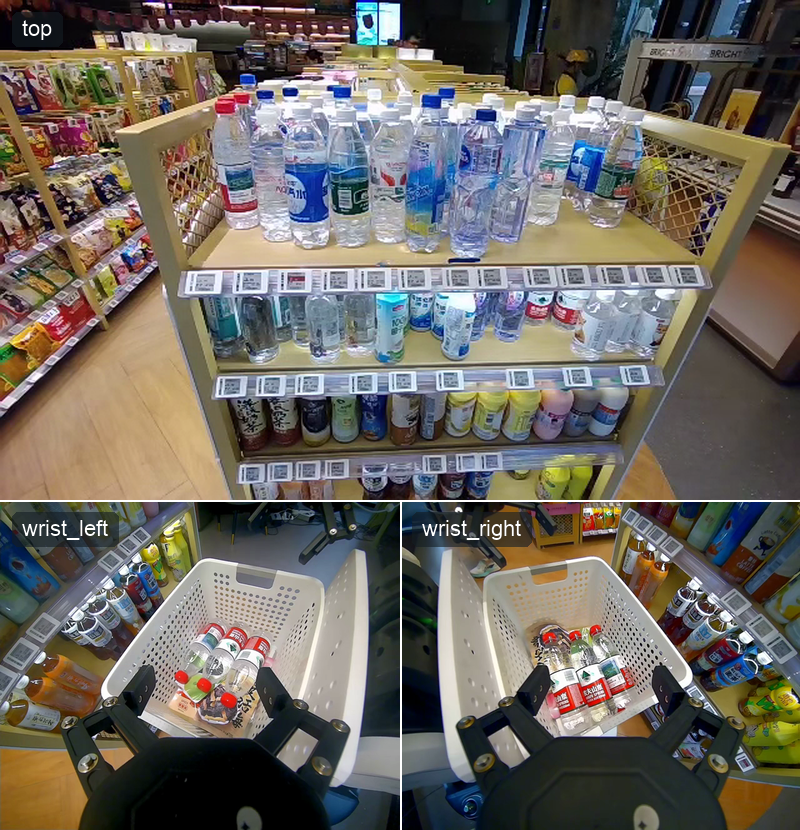}{Task 79555; episode 26401602; L2 1}{Pick the item shown in \texttt{<G1>} from the basket and place it in the circled region in \texttt{<G2>}.}
\storegroup{storeCleaning}{Trash cleaning \hfill Task arrivals (24 h): 29}
\storecase{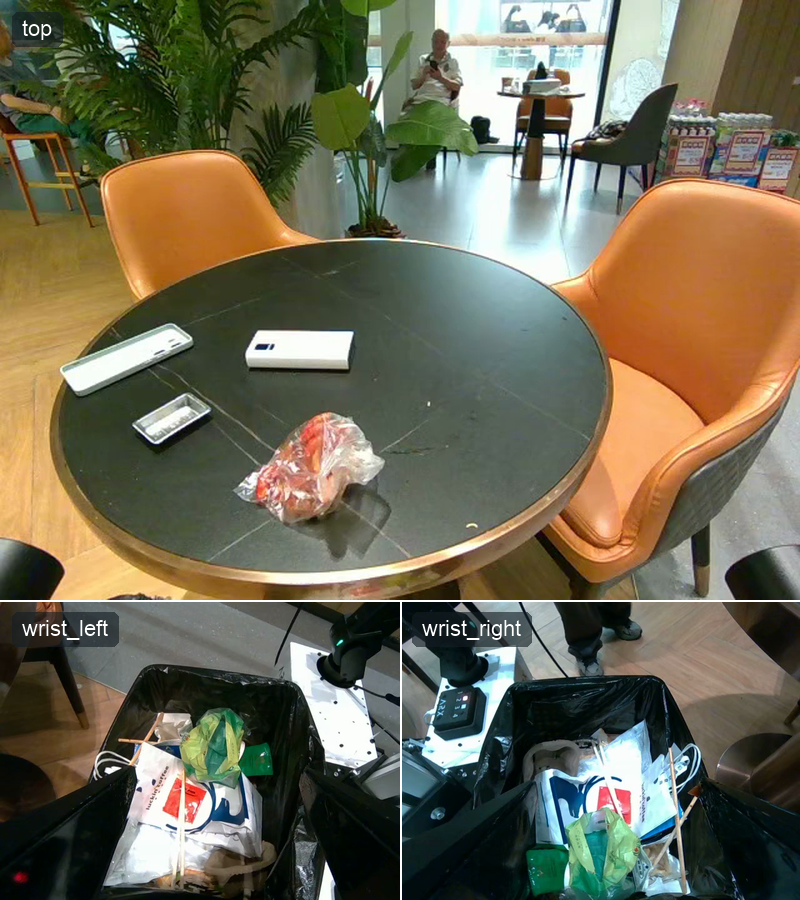}{Task 990730; episode 489; L2 1}{Pick the object inside the red bounding box in \texttt{<G1>} and place it in the trash bin.}
\storecase{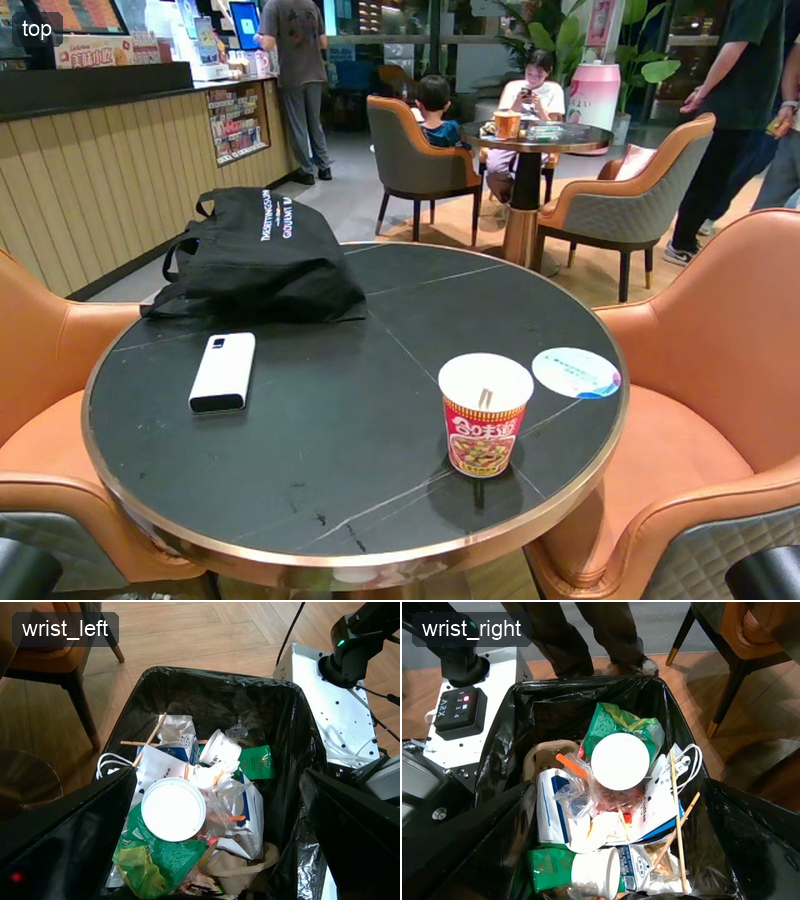}{Task 990730; episode 492; L2 3}{Pick the object inside the red bounding box in \texttt{<G1>} and place it in the trash bin.}
\end{longtable}
\endgroup

\end{document}